\pdfoutput=1
\documentclass[letterpaper]{article}
\usepackage[ccby]{aaai2027}
\usepackage[hyphens]{url}
\usepackage{graphicx}
\usepackage{natbib}
\usepackage{caption}
\usepackage{algorithm}
\usepackage{algorithmic}
\usepackage{amsmath,amssymb,mathtools}
\usepackage{amsthm}
\usepackage{bm}
\usepackage{microtype}

\usepackage{tikz}
\usetikzlibrary{arrows.meta,positioning,calc,fit}

\usepackage{stmaryrd}
\usepackage{newfloat}
\usepackage{listings}
\DeclareCaptionStyle{ruled}{labelfont=normalfont,labelsep=colon,strut=off}
\floatstyle{ruled}
\newfloat{listing}{tb}{lst}{}
\floatname{listing}{Listing}

\usepackage{booktabs}
\usepackage{cleveref}
\usepackage{thmtools}
\usepackage{thm-restate}

\title{Neural Certificate Distillation}
\author{
    William Bailkoski\textsuperscript{\rm 1},
    Filip Cano\textsuperscript{\rm 2},
    Mirco Giacobbe\textsuperscript{\rm 3},\\
    Thomas Henzinger\textsuperscript{\rm 2},
    Konstantin Kueffner\textsuperscript{\rm 4}
}
\affiliations{
    \textsuperscript{\rm 1}University of Bristol, Bristol, United Kingdom\\
    \textsuperscript{\rm 2}Institute of Science and Technology Austria (ISTA), Klosterneuburg, Austria\\
    \textsuperscript{\rm 3}University of Birmingham, Birmingham, United Kingdom\\
    \textsuperscript{\rm 4}University of Oxford, Oxford, United Kingdom
}

\usepackage{subcaption}

\newcommand{\gD}{\mathfrak{D}}

\newcommand{\dP}{\mathsf{P}}

\newcommand{\fF}{\mathfrak{f}}

\newcommand{\aB}{\mathcal{B}}
\newcommand{\aC}{\mathcal{C}}
\newcommand{\aD}{\mathcal{D}}
\newcommand{\aE}{\mathcal{E}}

\newcommand{\aG}{\mathcal{G}}

\newcommand{\aR}{\mathcal{R}}
\newcommand{\aS}{\mathcal{S}}
\newcommand{\aT}{\mathcal{T}}
\newcommand{\aU}{\mathcal{U}}
\newcommand{\aV}{\mathcal{V}}

\newcommand{\aX}{\mathcal{X}}

\newcommand{\rX}{X}

\newcommand{\cV}{v}

\newcommand{\cX}{x}
\newcommand{\cY}{y}

\newcommand{\vB}{\bm{b}}

\newcommand{\mA}{\bm{A}}

\newcommand{\mM}{\bm{M}}

\newcommand{\mc}{\mathfrak{M}}

\newcommand{\RN}{\mathbb{R}}
\newcommand{\NN}{\mathbb{N}}
\newcommand{\pNN}{\mathbb{N}_+}

\newcommand{\unsafe}{{\neg\mathrm{Safe}}}
\newcommand{\nonreach}{{\neg\mathrm{Reach}}}

\newcommand{\safe}{\mathrm{Safe}}
\newcommand{\reach}{\mathrm{Reach}}

\newcommand{\norm}[1]{\|#1\|}

\newcommand{\cert}{\fF}
\newcommand{\drift}{\gD}
\newcommand{\seq}[1]{\Vec{#1}}

\newcommand{\learner}{\mathrm{Learner}}
\newcommand{\verifier}{\mathrm{Verifier}}
\newcommand{\refuter}{\mathrm{Refuter}}

\newcommand{\conv}{\mathrm{Conv}}

\providecommand{\mpush}{\dP}

\newcommand{\diam}{\operatorname{diam}}

\newcommand{\Distill}{\mathsf{Distill}}

\newtheorem{theorem}{Theorem}
\newtheorem{example}{Example}
\newtheorem{remark}{Remark}
\newtheorem{lemma}{Lemma}

\newtheorem{assumption}{Assumption}
\newtheorem{proposition}{Proposition}

\begin{document}

\maketitle

\begin{abstract}
Certificates reduce the formal verification of global temporal properties of dynamical systems to local conditions on single functions: barrier certificates prove safety properties; ranking certificates prove liveness properties. Barrier and ranking certificates are learned using function templates, such as neural networks. The richer the template, the greater its capacity to discover a candidate certificate, but this expressivity trades learnability for verifiability, making formal verification expensive. In \emph{certificate distillation}, we train a neural network and interpolate its values at the vertices of a simplicial mesh. We verify the resulting piecewise-affine function and return it if all checks pass.
This decomposes verification into many independent, efficient checks that unlike the traditional methods need no Lipschitz assumptions and whose failures locate exactly the regions to refine. Our evaluation shows that certificate distillation outperforms traditional neural certificate learning.

\end{abstract}

\section{Introduction}

Certificates reduce global correctness properties of control systems to conditions on a single function. A barrier function witnesses safety, and a ranking supermartingale witnesses reachability, by satisfying finitely many one-step inequalities over the state space~\cite{CDPrajna2007,CDChakarov2013}.
Constructing such witnesses by hand is difficult over continuous state spaces, and recent years have therefore seen increasing interest in \emph{neural certificates}: candidate certificates learned from data and represented by neural networks, synthesised in a learner--verifier loop that alternates training with formal verification until a valid certificate is found~\cite{CDChatterjee2023}.

The representation that makes neural certificates easy to learn can make them hard to verify. While neural network verifiers have had major progress in the last years, they still struggle with scalability.
To verify a neural certificate, a verifier checks the certificate condition in a discretisation of the state space, and uses regularity properties of the neural network to reason about the network satisfying the certificate condition in the whole space.
This often requires to have a bound on the Lipschitz constant of the learnt certificate.
Standard global bounds compound multiplicatively with depth and are overly conservative, leading to prohibitively fine discretisations, while local fine-grained bounds are expensive to compute~\cite{zuhlke2025adversarial}.
This cost has to be paid at every iteration of the learner-verifier loop.

In this paper, we use model distillation to decouple the certificate representation of the certificate used for learning from the representation used for verification.
In \emph{certificate distillation}, the neural network learns a promising candidate, which is then distilled into a simple verification-friendly representation.
This representation is verified directly and, upon success, returned as a certificate.

\paragraph{Mesh certificates.}
We instantiate the student as a continuous piecewise-affine function over a simplicial mesh. The teacher is evaluated at mesh vertices. Values inside a simplex are obtained by affine interpolation. The resulting mesh certificate has three useful properties. Its parameters are finitely many vertex values. Its gradient is explicit on every simplex. Failed checks identify the current and successor regions that need a finer mesh. Verification uses exact local slopes of the student and a certified regularity bound for the system dynamics. It does not use a Lipschitz bound of neural teacher.

\paragraph{Guarantees.}
A failed student check has two possible causes. The student may approximate a good teacher too coarsely, or the teacher may itself violate the certificate condition or lack sufficient margin. We add a \emph{refuter} that examines the failed region. A teacher violation or low-margin state is sent back to the learner. A well-separated teacher value triggers local mesh refinement. This produces a learner--distiller--verifier architecture rather than forcing one verifier to analyse every neural candidate.

\paragraph{Contributions.}
\begin{itemize}
    \item[(i)] We formalise certificate distillation and prove teacher-independent soundness. Uniform convergence to a valid teacher alone does not ensure eventual student validity. A positive margin for every teacher constraint suffices.
    \item[(ii)] We develop mesh-based distillation, sound local verification, and adaptive refinement for deterministic discrete-time dynamics.
    \item[(iii)] We prove finite termination of adaptive conforming refinement under a positive validity margin, in the exact
and the sampled regime, and integrate distillation into an end-to-end synthesis procedure
    \item[(iv)] We report an empirical evaluation of neural certificate distillation, covering different variations and ablations of the method. We use the Fossil problems as our benchmark~\cite{CDEdwards2024}.
\end{itemize}

\section{Preliminaries \& Setting}
\label{sec:setup}

We are interested in properties, such as safety or reachability, of discrete-time dynamic systems, such as the interaction process of a controller with its environment.

\paragraph{Setting.}
A discrete-time dynamical system
$\mc\coloneqq (\aX, \aX_0, \dP)$ consists of a compact polytope state space
$\aX\subseteq \RN^{d}$, a set of initial states $\aX_0\subseteq \aX$,
and a transition function $\dP\colon \aX \to \aX$.
For each initial state $\cX_0\in\aX_0$, the system follows a trajectory,
$\seq{x}\coloneqq (x_t)_{t\in \NN}$, defined by $x_{t+1}=\dP(x_t)$, for $t\in \NN$.
A trajectory may or may not satisfy a given specification, which defines a desired behaviour of a dynamical system by restricting the set of permissible trajectories. Formally, a specification is a set of infinite trajectories
$\aS\subseteq\aX^\omega$.
A dynamical system $\mc$ satisfies the specification
$\aS$ if, for every initial state $\cX_0\in\aX_0$,
its trajectory is satisfies $\seq{x} \in \aS$.
\begin{example}
\label{ex:specs}
    A safety specification
    is defined by remaining in a set of safe states
    $\aX_\safe\subseteq\aX$, i.e., $\aS = \{ x_0, x_1, \dots \::\: \forall t, x_t\in \aX_\safe \}$.
 A reachability specification
 is defined by trajectories eventually reaching a set of target states
 $\aX_\reach\subseteq\aX$, i.e.,
 $\aS = \{ x_0, x_1, \dots \::\: \exists t\in \NN, x_t\in \aX_\reach \}$.
\end{example}
\begin{example}
\label{ex:running}
Consider the two-dimensional system with
$\aX=[-1,1]^2$,
initial set $\aX_0=[-0.2,0.2]^2$,
the specification's safe set
$\aX_\safe=[-0.9,0.9]^2$, and dynamics
$\rX_{t+1}=\mA\rX_t$, with
\begin{align*}
    \mA=\begin{bmatrix}0.9 & 0.05\\ -0.05 & 0.9\end{bmatrix}.
\end{align*}
\end{example}

\begin{assumption}[Black-box]
    We are given a fixed unknown discrete-time dynamical system $\mc\coloneqq (\aX, \aX_0, \dP)$ with evaluation access, i.e., for every $\cX\in \aX$ we may obtain the successor $\dP(\cX)$, and two known constants $\gamma_T,\gamma_\aX>0$, we assume $\mc$ to be $\gamma_T$-Lipschitz in time and $\gamma_\aX$-Lipschitz in space, i.e.,
    \begin{align}
        &\forall \cX, \cX'\in \aX \colon &&\| \dP(\cX) - \dP(\cX')\|\leq \gamma_\cX \|\cX- \cX'\| \\
       & \forall \cX \in \aX   \colon && \| \dP(\cX) - \cX \|\leq \gamma_T
    \end{align}
\end{assumption}

\noindent
Proving such specifications under a black-box assumption is particularly challenging over continuous state spaces. One established proof technique is to construct a certificate function that witnesses the satisfaction of the specification.

\paragraph{Certificates.}
A \emph{certificate} is a continuous function $\cert\colon\aX\to\RN$
satisfying a certificate condition $\varphi$, which is a finite conjunction of
state constraints,
\begin{align*}
    \varphi_{\mc, \cert}
    \equiv
    \psi_{\mc, \cert}^{(1)} \land \dots \land \psi_{\mc, \cert}^{(k)}
    \qquad\text{for } k\in\pNN .
\end{align*}
A state constraint restricts the certificate value of a state and
the certificate value of its successor on a region of the
state space.
Specifically, a state constraint $\psi$ is characterised by three
constants $\alpha,\beta,\gamma\in \RN$, a target region $\aR\subseteq \aX$,
and an inequality $\lesssim\in\{<,\leq\}$, and imposes
\begin{align*}
   \psi_{\mc, \cert}
   \equiv
   \forall \cX\in \aR \colon
   \underbrace{
   \alpha \cert(\cX)
   +
   \beta \cert(\mpush(\cX))
   +
   \gamma}_{\drift_{\mc, \cert}^\psi(\cX)}
   \lesssim 0 .
\end{align*}
The left-hand side is the \emph{drift} value
$\drift_{\mc, \cert}^\psi(\cX)$ of the state $\cX$.
This template captures the affine one-step conditions underlying many
standard certificates, including Lyapunov and barrier functions~\cite{CDEdwards2024}.

\begin{example}
\label{ex:certs}
The certificates we use in our evaluation are barrier and ranking functions.
    \emph{Barrier functions:}
    Let $\aX_\safe\subseteq\aX$ be a safe set and let
    $\aX_\unsafe\coloneqq\aX\setminus\aX_\safe$.
    A barrier function is a non-negative function $\cert$ satisfying the following conditions for some $\delta>0$.
    \begin{align*}
        \text{(i)} &&&\forall \cX\in\aX_0 \colon \cert(\cX)\leq 1-\delta,\\
       \text{(ii)} &&&\forall \cX\in\aX_\unsafe \colon \cert(\cX)\geq 1,\\
       \text{(iii)} &&&\forall \cX\in\aX_\safe \colon
       \cert(\dP(\cX)) \leq \cert(\cX).
    \end{align*}

   \emph{Ranking functions:}
    Let $\aX_\reach\subseteq\aX$ be a target set and let
    $\aX_\nonreach\coloneqq\aX\setminus\aX_\reach$.
    A ranking function is a non-negative function $\cert$ satisfying for a given $\epsilon>0$ and $a\in[0,\infty)$ the conditions:
    \begin{align*}
        \text{(i)} &&&\forall \cX\in\aX_\nonreach \colon
        \cert(\dP(\aX))\leq \cert(\aX) - \epsilon, \\
      \text{(ii)}  &&& \forall \cX\in\aX_0\colon \cert(\cX)\leq a.
    \end{align*}

    Both are classical certificates. We show they indeed guarantee safety and reachability, respectively, in \Cref{app:certificate-soundness}.
\end{example}

\begin{figure*}[t]
\centering
\resizebox{0.9\textwidth}{!}{\begin{tikzpicture}[
  font=\small,
  box/.style={draw,rounded corners=2pt,align=center,
              minimum width=18mm,minimum height=8mm,inner sep=2pt},
  art/.style={draw,densely dotted,rounded corners=2pt,align=center,
              minimum width=18mm,minimum height=8mm,inner sep=2pt},
  arr/.style={-{Latex[length=2mm]},semithick},
  lbl/.style={font=\footnotesize,inner sep=2pt}
]
  \node[box] (learn) at (0,0)       {$\learner$};
  \node[art] (teach) at (3.1,0)     {teacher\\$\cert_\Theta$};
  \node[box] (dist)  at (6.2,0)     {$\mathrm{Distiller}$};
  \node[art] (stud)  at (9.3,0)     {student\\$\cert_\aT$};
  \node[box] (ver)   at (12.4,0)    {$\verifier$};
  \node[art] (cert)  at (15.5,0)    {verified\\certificate};
  \node[box] (ref)   at (9.3,-1.35) {$\refuter$};

  \draw[arr] (learn) --
      node[lbl,above,yshift=12pt]           {\scriptsize train on $\aD$} (teach);
  \draw[arr] (teach) --
      node[lbl,above,yshift=12pt,pos=0.35]  {\scriptsize evaluate}       (dist);
  \draw[arr] (dist)  --
      node[lbl,above,yshift=12pt] (e3)      {\scriptsize interpolate}    (stud);
  \draw[arr] (stud)  --
      node[lbl,above,yshift=12pt] (e4)      {\scriptsize local checks}   (ver);
  \draw[arr] (ver)   --
      node[lbl,above,yshift=12pt]           {\scriptsize pass}           (cert);

  \node[draw,dashed,rounded corners=3pt,inner sep=5pt,fill=none,
        fit=(dist)(stud)(ver)(ref)(e3)(e4)] (inner) {};
  \node[font=\scriptsize,anchor=north east,inner sep=4pt]
        at (inner.north east) {
        };

  \draw[arr] (ver.south) |-
      node[lbl,above,pos=0.68] {\scriptsize failed region}          (ref.east);
  \draw[arr] (ref.west)  -|
      node[lbl,above,pos=0.33] {\scriptsize refine mesh}            (dist.south);
\draw[arr] (ref.south) -- ++(0,-0.5) -|
    node[lbl,above,pos=0.25] {\scriptsize teacher defect: retrain} (learn.south);
\end{tikzpicture}}
\caption{Distillation-augmented certificate synthesis. The learner trains a
neural teacher on $\aD$; the distiller evaluates it at the mesh vertices and
interpolates affinely to obtain the student $\cert_\aT$, which the verifier
discharges by local per-simplex checks. Only the student is verified, and only
a verified student is returned. A failed check yields a constraint and a
region; the refuter searches that region for a teacher defect. A defect is
added to $\aD$ and the teacher is retrained, otherwise the mesh is refined and
the same teacher is distilled again. Inside the dashed frame the teacher is
unchanged, so refinement never triggers retraining.}
\label{fig:pipeline}
\end{figure*}
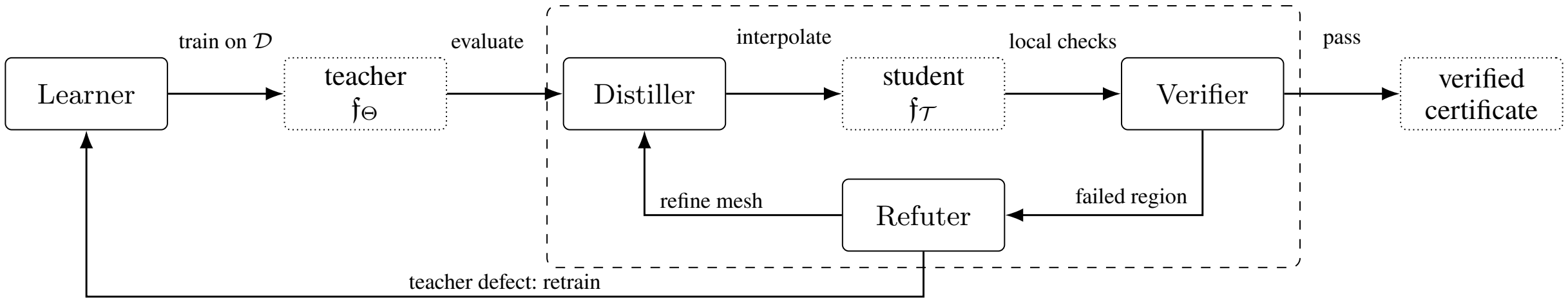

\paragraph{Learner-verifier loop.}
Obtaining such certificates by hand is usually quite challenging, which is why they are increasingly learned.
Using counterexample guided inductive synthesis (CEGIS). Here, a learner is trained on a data set to propose a certificate candidate, a verifier checks the certificate condition, and provides a counter example upon violation, which is used to augment the learners dataset~\cite{ChatterjeeHLZ23}.

\paragraph{Neural certificates.}
A neural certificate $\cert_\Theta$ is a certificate function represented as a neural network with parameters $\Theta$,
learned by minimising constraints violations over sampled states.
For a data set $\aD\subseteq\aX$, and parameters $\Theta$, the loss of the certificate
$ \varphi_{\mc, \cert}
    =
    \psi_{\mc, \cert}^{(1)} \land \dots \land \psi_{\mc, \cert}^{(k)}$
    is
\begin{align*}
    \ell(\Theta,\aD)
    \coloneqq
    \sum_{i=1}^k
    \sum_{\cX\in\aD\cap\aR_i}
    \Bigl[
        \drift_{\mc,\cert_\Theta}^{\psi_i}(\cX)+\xi_i
    \Bigr]_+ ,
\end{align*}
where $[x]_+ = \max\{0, x\}$, and $\xi_i>0$ is a training margin that encourages robust behaviour.
Even if a certificate minimising the loss satisfies the conditions at the states in $\aD$, this is no guarantee that the certificate property is satisfied. Proving the condition for all states requires verification.

\paragraph{Certificate verification.}
Given a neural certificate $\cert_\Theta$ and a certificate $\varphi$ condition with $k$ constraints,
we define its worst-case residual as $r_i(\cert)$ as
\begin{align}
\label{eq:certificate_residual}
    r_i(\cert)
    \coloneqq
    \sup_{\cX\in\aR_i}
    \left(
        \alpha_i\cert(\cX)
        +\beta_i\cert(\dP(\cX))
        +\gamma_i
    \right).
\end{align}
A verifier must establish $r_i(\cert)\lesssim 0$ for each $i\in [k]$.
A \emph{sound} verifier returns, for each constraint $\psi_i$, an upper bound
$\overline r_i\geq r_i(\cert)$, and accepts $\cert$ only when
$\overline r_i\mathrel{\lesssim_i}0$. Its \emph{conservatism}
$\overline r_i-r_i(\cert)\geq0$ measures how much the bound overshoots.
The verification step is usually done by encoding the conditions on the residuals as SMT or MILP problems and using established solvers. Not only are those approaches limited to small neural networks due to scalability issues, they require a formal model of the dynamics and are therefore not suitable for our black-box setting.

\paragraph{Branch and bound.}
A black-box alternative is Lipschitz-based grid verification. Suppose that
$\cert_\Theta$ is $\gamma_\Theta$-Lipschitz, then the drift of constraint $\psi_i$ is Lipschitz
with constant
\begin{align*}
    \gamma_i^{\drift}
    \coloneqq
    \bigl(|\alpha_i|+|\beta_i|\gamma_\aX\bigr)\gamma_\Theta .
\end{align*}
Partition $\aR_i$ into rectangles $\aE$. For each cell, choose a representative
$\bar\cX_\aE\in\aE$ and let
$\rho_\aE\geq\sup_{\cX\in\aE}\|\cX-\bar\cX_\aE\|$. Lipschitz continuity gives
\begin{align*}
    \sup_{\cX\in\aE}
    \drift_{\mc,\cert_\Theta}^{\psi_i}(\cX)
    \leq
    \drift_{\mc,\cert_\Theta}^{\psi_i}(\bar\cX_\aE)
    +\gamma_i^{\drift}\rho_\aE .
\end{align*}
The cell is verified when this upper bound satisfies the constraint. If the
representative itself violates the constraint, it is a counterexample;
otherwise, the unresolved cell is subdivided and checked again. This
branch-and-bound procedure is sound, but conservative global Lipschitz require fine discretisation which makes verification difficult.

\section{Distillation-augmented Certificate Synthesis}
\label{sec:framework}

\paragraph{Motivation.}
The commonly CEGIS operates under conflicting objectives. We want to use
expressive neural certificates can be learned effectively. However, the nonlinear structure makes direct
verification through. Conversely, restricting synthesis to a class that can
be verified efficiently may limit the certificates that can be discovered.
For example, Lipschitz-based branch and bound retains the expressive neural
representation, but conservative global bounds can require prohibitively fine
partitions. This raises the question:
\begin{align*}
    \text{\emph{Can we certify the system without verifying the certificate?}}
\end{align*}

\paragraph{Certificate distillation.}
We separate the representation used for learning from that used for
verification. We interpret the expressive neural network as a neural \emph{teacher} $\cert_\Theta$, and distil its knowledge into a simpler \emph{student} $\cert_\Lambda$ from a tractable verification class. The student need not over- or under-approximate the teacher: after distillation, it is an independent certificate candidate. Only the student is
passed to the verifier and returned upon successful verification. Consequently,
distillation quality affects refinement and termination, but not soundness.

\paragraph{Certificate refutation.}
When verification of the student fails, the verifier identifies a failed
constraint and an implicated region. Within this region, the refuter searches
for a state at which the neural teacher violates the same constraint or fails
to attain the prescribed training margin. Any defect found constitutes a
counterexample for retraining the teacher. Failure to find a defect therefore
provides no validity guarantee and serves only as a heuristic signal that the
student representation should be refined.

\paragraph{Distillation-augmented certificate synthesis.}
The complete procedure is illustrated in \Cref{fig:pipeline}. The learner first constructs a neural teacher
from the current training set, after which the teacher is distilled and the
resulting student is verified. A verified student is returned immediately. If
verification fails, the refuter searches the implicated region for a teacher
defect. A detected defect is added to the training set and the teacher is
retrained; otherwise, the implicated current and successor regions are refined
and the same teacher is distilled again. Since termination with a certificate
is possible only after sound verification of the student, neither an invalid
teacher nor an incomplete refuter can cause false acceptance.

\begin{remark}
    If the refinement--distillation sequence converges and the teacher
strictly violates some constraint, every sufficiently refined student also
violates that constraint, so no sound verifier can accept it; see
\Cref{thm:abstract-termination}. This does not amount to verifying
or formally rejecting the teacher itself, and an earlier valid student may
still be accepted, which is sound because the student is the returned
certificate.
\end{remark}

\section{Certificate Distillation}
\label{sec:distillation}
In this section, we outline the main properties of certificate distillation in general, agnostic to the distillation method.

\paragraph{Distillation.}
Let $\mathfrak L$ be a family of distillation structures. Each
$\Lambda\in\mathfrak L$ defines a finitely parameterised student class
$\aG_\Lambda\subseteq C(\aX)$ and a distillation map
\begin{align*}
    \Distill_\Lambda:C(\aX)\to\aG_\Lambda,
    \qquad
    \cert_\Lambda\coloneqq\Distill_\Lambda(\cert_\Theta).
\end{align*}
After distillation, the student is verified independently of the teacher and,
upon acceptance, becomes the certificate.

\paragraph{Refinement.}
A refinement relation $\preceq$ on $\mathfrak L$ specifies when one
distillation structure is finer than another. Starting from $\Lambda_0$, a
refinement rule uses the feedback $F_n$ from a failed verification attempt to
produce
\begin{align*}
    \Lambda_{n+1}
    =\mathsf{Refine}(\Lambda_n,F_n),
    \qquad
    \Lambda_n\preceq\Lambda_{n+1}.
\end{align*}
For a teacher $\cert_\Theta$, the structures induce an adaptive
sequence of distillation maps $(\Distill_{\Lambda_n})_{n\in\NN}$ and students
\begin{align*}
    \cert_n\coloneqq\Distill_{\Lambda_n}(\cert_\Theta),
    \qquad n\in\NN.
\end{align*}
Thus refinement does not modify the previous student directly: it constructs a
new student from the same teacher using a finer distillation structure.

\paragraph{Convergence.}
A refinement--distillation sequence $(\cert_n)_{n\in\NN}$ is convergent for $\cert_\Theta$ if $ \norm{\cert_n-\cert_\Theta}_\infty\longrightarrow0.$
Uniform convergence alone does not guarantee that a valid student is obtained
after finitely many refinements.

\begin{example}
\label{ex:convergence-not-enough}
    The condition $\cert(x)\leq0$ on $[0,1]$ is satisfied by $\cert\equiv0$. The students $\cert_n\equiv1/n$ converge uniformly to the teacher, but all violate the condition.
\end{example}

\paragraph{Termination under nonzero margins.}
For termination, we need a quantitative gap between the teacher and the constraint
boundary. Recall the residual $r_i$ from \Cref{eq:certificate_residual} and
define the \emph{teacher margin} $m_i\coloneqq-r_i(\cert_\Theta)$. The residual
of a candidate cannot move far under a uniform perturbation: for all
$\cert,\widetilde\cert\in C(\aX)$,
\begin{align}
\label{eq:residual-stability}
    \bigl|r_i(\widetilde\cert)-r_i(\cert)\bigr|
    \leq(|\alpha_i|+|\beta_i|)\norm{\widetilde\cert-\cert}_\infty ,
\end{align}
which follows by subtracting the two drift expressions pointwise
(\Cref{lem:residual-stability}). Applying \Cref{eq:residual-stability} to the
student $\cert_n$ and the teacher $\cert_\Theta$ gives
\begin{align}
\label{eq:termination-spine}
    r_i(\cert_n)
    \leq-m_i+(|\alpha_i|+|\beta_i|)\norm{\cert_n-\cert_\Theta}_\infty .
\end{align}
A positive margin dominates the approximation error once the students are close
enough, and a negative margin makes every sufficiently refined student invalid.
Nothing follows when a residual is exactly zero, as
\Cref{ex:convergence-not-enough} shows.

\begin{theorem}[Finite validity and eventual invalidity]
\label{thm:abstract-termination}
Suppose $\norm{\cert_n-\cert_\Theta}_\infty\to0$.
\begin{enumerate}
    \item If $m_i>0$ for every constraint $i$, then $\cert_n$ is a valid
    certificate for all sufficiently large $n$.
    \item If $m_j<0$ for some constraint $j$, then $\cert_n$ violates $\psi_j$
    for all sufficiently large $n$, and no sound verifier can accept it.
\end{enumerate}
\end{theorem}

\noindent
Validity is not yet acceptance: a sound verifier accepts $\cert_n$ only once
its conservatism on every constraint falls below $|r_i(\cert_n)|$. We establish
this for mesh distillation in \Cref{thm:mesh-termination}.

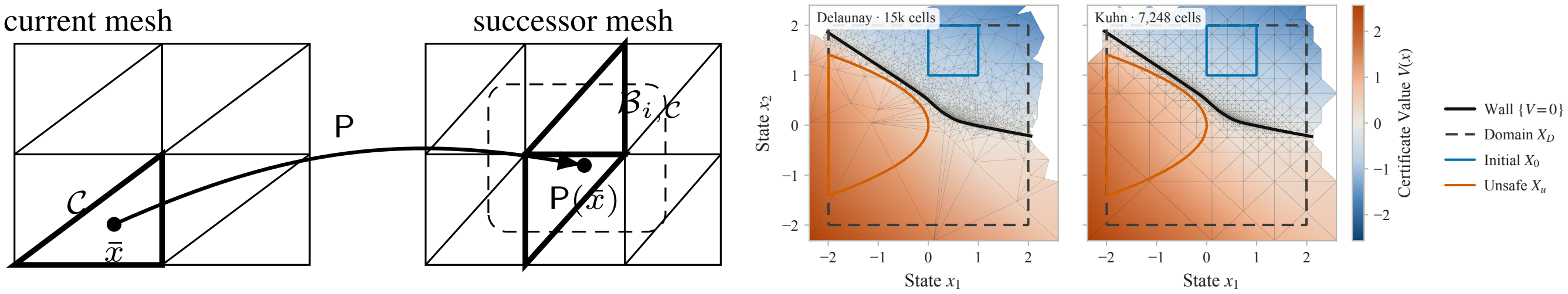
\begin{figure*}[t]
    \centering

    \newcommand{\panelheight}{3.5cm}

    \begin{subfigure}[t]{0.46\textwidth}
        \vspace{0pt}
        \centering
        \resizebox{!}{3.2cm}{\begin{tikzpicture}[x=0.56cm,y=0.56cm,font=\scriptsize]
          \draw (0,0) rectangle (4,3);
          \draw (2,0)--(2,3);
          \draw (0,1.5)--(4,1.5);
          \draw (0,0)--(2,1.5)--(4,3);
          \draw (0,1.5)--(2,3);
          \draw (2,0)--(4,1.5);

          \draw[very thick]
              (0,0)--(2,0)--(2,1.5)--cycle;

          \coordinate (xbar) at (1.35,0.55);
          \fill (xbar) circle (1.6pt);
          \node[below] at (1.35,0.52) {$\bar x$};
          \node[above] at (1.0,2.95) {current mesh};
          \node at (0.85,0.85) {$\aC$};

          \begin{scope}[xshift=3.12cm]
            \draw (0,0) rectangle (4,3);
            \draw (1.35,0)--(1.35,3);
            \draw (2.7,0)--(2.7,3);
            \draw (0,1.5)--(4,1.5);
            \draw (0,0)--(1.35,1.5)--(2.7,3);
            \draw (1.35,0)--(2.7,1.5)--(4,3);
            \draw (0,1.5)--(1.35,3);
            \draw (2.7,0)--(4,1.5);

            \draw[densely dashed,rounded corners]
                (0.85,0.45) rectangle (3.25,2.45);

            \draw[very thick]
                (1.35,0)--(2.7,1.5)--(1.35,1.5)--cycle;
            \draw[very thick]
                (1.35,1.5)--(2.7,1.5)--(2.7,3)--cycle;

            \coordinate (pbar) at (2.15,1.35);
            \fill (pbar) circle (1.6pt);
            \node[below] at (2.15,1.31) {$\dP(\bar x)$};
            \node[above] at (2.0,2.95) {successor mesh};
            \node at (3.05,2.15) {$\aB_{i,\aC}$};
          \end{scope}

          \draw[-{Latex[length=2mm]},thick]
              (xbar) to[bend left=17]
              node[above] {$\dP$}
              (pbar);
        \end{tikzpicture}}
    \end{subfigure}
    \hfill
    \begin{subfigure}[t]{0.52\textwidth}
        \vspace{0pt}
        \centering
        \includegraphics[
            height=\panelheight,
            keepaspectratio
        ]{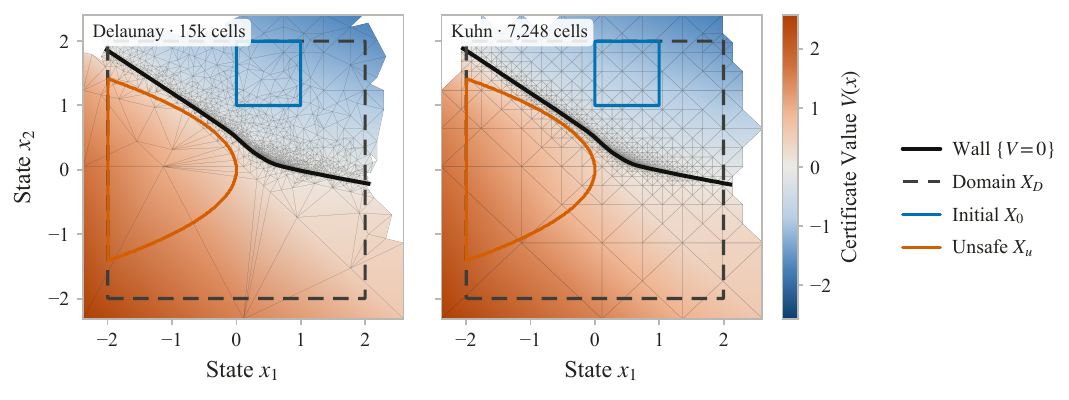}
    \end{subfigure}

    \caption{
        Illustration of local verification and barrier synthesis.
        \textbf{Left:} To verify constraint $\psi_i$ on simplex $\aC$,
        the verifier evaluates the drift at the representative point
        $\bar x$, over-approximates the states reachable in one step from
        $\aC$ by the convex set $\aB_{i,\aC}$ (dashed), and bounds the
        successor term by the largest student slope among the simplices
        intersecting $\aB_{i,\aC}$ (bold).
        \textbf{Right:} An illustrative problem together with the barrier
        functions synthesized using the Kuhn and Delaunay triangulations.
    }
    \label{fig:verification-and-triangulations}
\end{figure*}

\section{Mesh-based Distillation}

There are many potential choices of student and distillation method.
In this paper, we propose to distil the neural certificate into a piecewise-affine function, defined on a triangulation of the state space that can be refined on demand.
On each simplex, the student is affine, so its Euclidean Lipschitz constant equals the norm of its gradient.
Note that a natural choice for distillation of a neural network model is a smaller neural network.
In our case, this would defeat the purpose of having a verification-friendly model.

\subsection{Mesh Representation}
We build the student by evaluating the teacher at multiple points in the input space, which serves subsequently as the vertices of a triangulation.

\paragraph{Triangulation.}
A $d$-simplex is the convex hull $\aC=\conv\{\cV_0,\ldots,\cV_d\}$ of $d+1$ affinely independent vertices. Every $\cX\in\aC$ has unique barycentric coordinates $\lambda_0,\ldots,\lambda_d\geq0$ with $\sum_j\lambda_j=1$ and $\cX=\sum_j\lambda_j\cV_j$. A triangulation $\aT$ of $\aX$ is a finite collection of simplices covering $\aX$ such that two simplices intersect only in a shared face. We write $\aV(\aT)$ for its vertices.

\paragraph{Triangulation types.}
There are many ways of building triangulations of a state space.
Unless stated otherwise, all theoretical guarantees apply to any triangulation.
In this paper, we use both Kuhn and Delaunay triangulations.
Kuhn triangulations split an axis-aligned grid cell into $d!$ simplices and support simple point location~\cite{CDKuhn1960}. Delaunay triangulations support unstructured point insertion and local adaptation~\cite{CDBowyer1981,CDWatson1981}.

\paragraph{Mesh distillation}
Given a teacher $\cert_\Theta$ and a triangulation $\aT$, the mesh student $\cert_\aT$ stores the teacher value at every mesh vertex and interpolates inside each simplex:
\begin{align}
\label{eq:mesh-interpolation}
    \cert_\aT(\cX)
    =\sum_{j=0}^{d}\lambda_j\cert_\Theta(\cV_j)
    \quad\text{for }\cX=\sum_{j=0}^{d}\lambda_j\cV_j\in\aC.
\end{align}
Shared faces use shared vertex values, so $\cert_\aT$ is well-defined and continuous.
For a fixed $\aC=\conv\{\cV_0,\ldots,\cV_d\}$, define
\begin{align*}
\mM_\aC&=[\cV_1-\cV_0\ \cdots\ \cV_d-\cV_0],\\
\vB_\aC&=[\cert_\Theta(\cV_1)-\cert_\Theta(\cV_0),\ldots,
\cert_\Theta(\cV_d)-\cert_\Theta(\cV_0)]^\top.
\end{align*}
Then $\cert_\aT$ is affine on $\aC$ and
\begin{align}
\label{eq:mesh-gradient}
 \nabla\cert_\aT|_{\aC}=\mM_\aC^{-\top}\vB_\aC,
 \qquad
 \gamma_\aC^{\cert}\coloneqq\norm{\mM_\aC^{-\top}\vB_\aC}.
\end{align}
Thus $\gamma_\aC^{\cert}$ is the exact local Lipschitz constant of the affine piece.
Note that it depends only on the mesh geometry and the values of the teacher on the vertices of the triangulation.
The distance between the student and teacher is bounded
\begin{equation}
\label{eq:mesh-error}
 \sup_{\cX\in\aC}|\cert_\aT(\cX)-\cert_\Theta(\cX)|
 \leq \gamma_\Theta\diam(\aC),
\end{equation}
where $\gamma_\Theta$ is the Lipschitz constant of the teacher.
The two displayed quantities play different roles.
\Cref{eq:mesh-gradient} is exact and is what the verifier uses;
\Cref{eq:mesh-error} is a bound and is what drives the refinement analysis.
We treat them in turn in \Cref{sec:mesh-verification,sec:mesh-refinement}.

\subsection{Verification of a Mesh Certificate}
\label{sec:mesh-verification}

Verification of a mesh certificate decomposes into one check per constraint and
simplex. Each check bounds the drift over a single simplex, using the exact
slope of the affine piece there and a regularity bound for the dynamics. The
number of pieces and their arrangement never enter an individual check, and no
Lipschitz bound for the teacher is required.

\paragraph{Local checks.}
Fix a constraint $\psi_i$ and a simplex $\aC$. Its active region is
$\aU_{i,\aC}=\aR_i\cap\aC$, and simplices with empty active region require no
check. Choose a representative $\bar\cX_{i,\aC}\in\aU_{i,\aC}$ and a certified
radius $ \rho_{i,\aC}\geq
 \sup_{\cX\in\aU_{i,\aC}}\norm{\cX-\bar\cX_{i,\aC}},$
e.g., the diameter of the simplex $\rho_{i,\aC}=\diam(\aC)$.
Moreover, we assume a local Lipschitz constant $\gamma_{i,\aC}$ of $\dP$ on
$\aU_{i,\aC}$; it $\gamma_{i,\aC}$ must be provided by the user and is upper bounded by $\gamma_\aX$.

\paragraph{The successor patch.}
The drift of a state in $\aC$ also depends on the student at its successor, and
successors of $\aU_{i,\aC}$ need not lie in a single simplex. The verifier
therefore works with a convex enclosure $\aB_{i,\aC}\subseteq\aX$ of the
one-step image, as illustrated in \Cref{fig:verification-and-triangulations} (left). One sound choice
\begin{align*}
 \aB_{i,\aC}
 =\aX\cap
 \bigl\{y:\norm{y-\dP(\bar\cX_{i,\aC})}
 \leq \gamma_{i,\aC}\rho_{i,\aC}\bigr\},
\end{align*}
and a model-specific reachable-set enclosure can be tighter. Over this patch,
the steepest affine piece of the student is
\begin{align*}
 \gamma_{i,\aC}^{\rm succ}
 =\max\{\gamma_{\aC'}^{\cert}:\aC'\in\aT,\ \aC'\cap\aB_{i,\aC}\neq\emptyset\}.
\end{align*}
Both terms of the drift are now controlled, so the drift is Lipschitz on the
active region with constant
\begin{align}
\label{eq:drift-lipschitz}
 \gamma_{i,\aC}^{\drift}
 =|\alpha_i|\gamma_\aC^{\cert}
  +|\beta_i|\gamma_{i,\aC}\gamma_{i,\aC}^{\rm succ},
\end{align}
and it suffices to evaluate the drift once and add the worst-case variation
over $\aU_{i,\aC}$. Writing $\lesssim_i$ for the relation of $\psi_i$, the
verifier checks
\begin{align}
\label{eq:local-mesh-check}
 \drift_{\mc,\cert_\aT}^{\psi_i}(\bar\cX_{i,\aC})
 +\gamma_{i,\aC}^{\drift}\rho_{i,\aC}
 \mathrel{\lesssim_i}0 .
\end{align}
Hence, the exact mesh slopes of \Cref{eq:mesh-gradient} are used by the verifier at every check.
The teacher constant $\gamma_\Theta$ is never evaluated (its existence matters
only for the termination argument in \Cref{sec:mesh-refinement}).
Moreover, evaluating the drift at the representative costs one dynamics query, one
point-location query in the successor mesh, and one affine interpolation.
Constructing the local bound additionally requires identifying the successor
simplices intersecting $\aB_{i,\aC}$ and taking the maximum of their cached
slopes.

\begin{theorem}[Sound local verification]
\label{thm:mesh-verification}
If \Cref{eq:local-mesh-check} holds for every constraint and every active
simplex, using the relation $\lesssim_i$ of $\psi_i$, then $\cert_\aT$ is a
valid certificate.
\end{theorem}

\begin{figure*}[t]
    \centering
    \newlength{\comparisonfigureheight}
    \setlength{\comparisonfigureheight}{3.8cm}

    \begin{subfigure}[t]{0.49\textwidth}
        \centering
        \includegraphics[
            height=\comparisonfigureheight,
            keepaspectratio
        ]{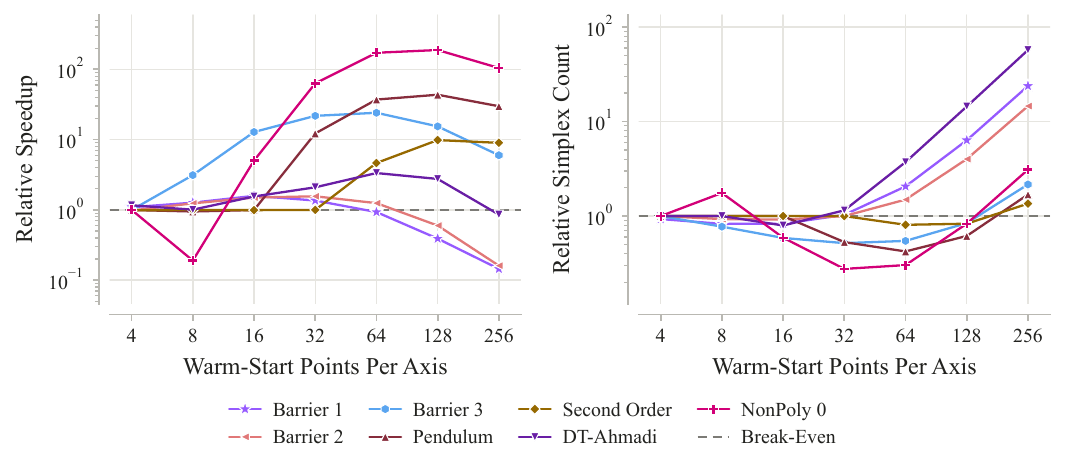}
    \end{subfigure}
    \hfill
    \begin{subfigure}[t]{0.49\textwidth}
        \centering
        \includegraphics[
            height=\comparisonfigureheight,
            keepaspectratio
        ]{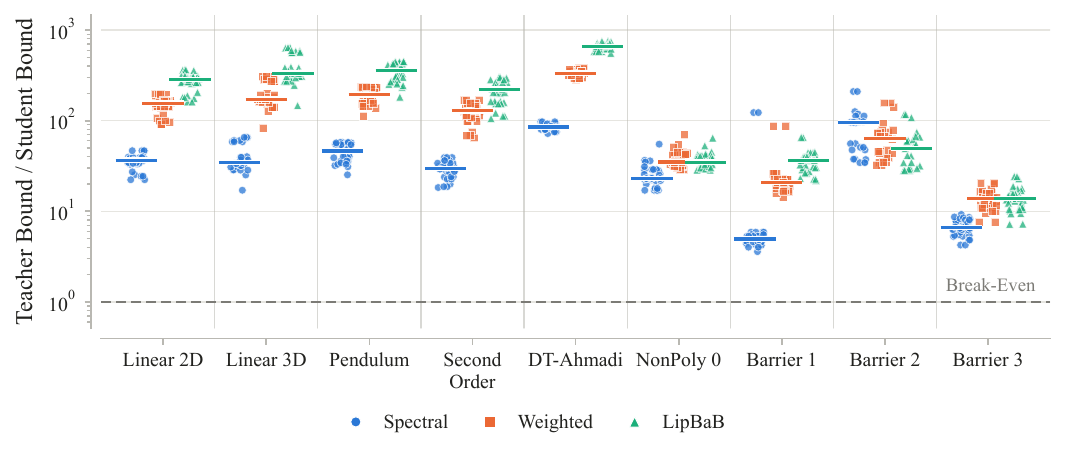}
    \end{subfigure}
    \caption{\textbf{Left:} Observed speedup of mesh verification using a
        uniform warm start (left), and proportion of final simplices relative
        to the cold start (right). \textbf{Right:} Lipschitz bound of the teacher and student networks.}
        \label{fig:warm-and-lip}
\end{figure*}

\subsection{Mesh Refinement}
\label{sec:mesh-refinement}
When the current mesh certificate cannot yet be verified, we locally refine the mesh to tighten the verification bounds precisely where they remain inconclusive.

\paragraph{Refinement schemes.}
To ensure soundness, refinement must preserve conformity, i.e., the intersection of any two
distinct simplices in the refined mesh is either empty or a common face of
both, so that no hanging nodes are introduced. Otherwise, the student is no longer continuous.
For termination it must also control element
quality. Specifically, we need a nested scheme with finite
branching and uniform contraction: there is a $q<1$ such that every child of
a refined simplex has diameter at most $q$ times the parent diameter. The
generated meshes must also be shape regular, since sliver simplices can lead
to arbitrarily large interpolation constants. Compatible simplicial
bisection provides these properties~\cite{CDMaubach1995,CDTraxler1997}. Delaunay point insertion is
useful in practice but provides neither automatically, so a Delaunay
implementation must monitor minimum angles.

\paragraph{Fairness and budget.}
A refinement policy is fair when a cell that repeatedly participates in a
failed check is not ignored indefinitely. Our implementation prioritises the
largest current or successor cell of a failed pair. It also enforces a
refinement budget, and exceeding the budget returns the candidate to the
learner. This affects completeness, not soundness.

\paragraph{Termination.}
Refinement produces triangulations $\aT_0\preceq\aT_1\preceq\cdots$ and
students $\cert_n\coloneqq\Distill_{\aT_n}(\cert_\Theta)$. If the mesh
diameters vanish, \Cref{eq:mesh-error} gives
$\norm{\cert_n-\cert_\Theta}_\infty\to0$, so \Cref{thm:abstract-termination}
applies and a teacher with positive margin eventually yields a valid student.
Validity is still not acceptance, because every check carries the slack
$\gamma_{i,\aC}^{\drift}\rho_{i,\aC}$ of \Cref{eq:local-mesh-check}. The
following theorem bounds that slack and turns it into an explicit diameter
below which every check passes. For a failed pair $(i,\aC)$, let $h_{i,\aC}$
denote the largest diameter among $\aC$ and all cells meeting $\aB_{i,\aC}$.
Constraints with $\alpha_i=\beta_i=0$ are checked directly and omitted from the
analysis.

\begin{theorem}[Finite mesh refinement]
\label{thm:mesh-termination}
Suppose the teacher is $\gamma_\Theta$-Lipschitz for some $\gamma_\Theta>0$ and
has margin at least $\varepsilon>0$ for every constraint. Suppose
$\gamma_{i,\aC}\leq K$. Assume nested, finitely branching refinement with uniform
contraction, a uniform bound $c_{\rm sh}(\aC)\leq c_{\rm sh}$, and a fair
largest-cell policy on failed checks. Every check passes once
\begin{align}
\label{eq:mesh-threshold}
 h_{i,\aC}
 \leq
 \frac{\varepsilon}{2\gamma_\Theta\max_i\left[(|\alpha_i|+|\beta_i|)
 +c_{\rm sh}(|\alpha_i|+|\beta_i|K)\right]}.
\end{align}
Hence the refinement loop terminates after finitely many steps with a verified
mesh certificate.
\end{theorem}

The threshold involves $\gamma_\Theta$ and $c_{\rm sh}$, but neither is
computed: the implemented verifier only evaluates \Cref{eq:local-mesh-check}
with the exact mesh slopes of \Cref{eq:mesh-gradient}.

\begin{table}[t]
    \centering
    \footnotesize
    \setlength{\tabcolsep}{4pt}
    \begin{tabular}{@{}lrrrrr@{}}
        \toprule
        Method & Mean & Median & Std.\ & Min & Max\\
        \midrule
        \multicolumn{6}{@{}l}{\emph{Verification time [s]}}\\
        Grid     & 1302.1 & 801.3 & 1280.0 & 602.7 & 6252.3\\
        Delaunay &  611.5 &  45.2 & 1142.6 &   6.9 & 3824.0\\
        Kuhn     &  494.7 &  40.1 & 1102.9 &   7.2 & 3760.7\\
        \addlinespace
        \midrule
        \multicolumn{6}{@{}l}{\emph{Number of cells}}\\
        Grid     & 341.5M & 101.8M & 601.5M & 410,945 & 2.48B\\
        Delaunay & 54,781 &  16,200 &  91,175 &     802 & 396,890\\
        Kuhn     & 33,828 &  13,400 &  48,001 &     552 & 203,582\\
        \bottomrule
    \end{tabular}
    \caption{Statistics for verification time and number of regions
    across the 96 matched experiments.
    }
    \label{tab:verification_summary}
\end{table}

\section{Experiments}

We compare mesh initialisations, triangulations and refutation strategies.

\paragraph{Benchmark.}
We use the safety and stability problems from the
FOSSIL~2.0 benchmark portfolio~\cite{CDEdwards2024}.
We also add a hand-made
linear system to expose dimensional and local-refinement effects.
An example problem is illustrated in~\Cref{fig:verification-and-triangulations} (right).

We compare verification methods within the neural certificate synthesis
pipeline. Direct piecewise-affine synthesis is outside the scope of this comparison. Hence, we structure our evaluation around four research questions:
\textbf{(RQ1)} asks which optimiser gives the best quality--time trade-off for the refuter.
\textbf{(RQ2)} asks how the mesh warm start and triangulation approach affect refinement
stages, time to certificate, and final mesh size.
\textbf{(RQ3)} asks how efficient is the verification of the student network after distillation compared to its neural teacher.
Finally, \textbf{(RQ4)} asks how the different elements of the augmented CEGIS pipeline improve the efficiency of the certification.
Full experimental details, including benchmark fine description, measurement conventions, and additional results are in \Cref{app:experiments}.

\paragraph{Refuter optimiser (RQ1).}
We first compare random and grid search, gradient ascent, AdaLIP~\cite{adalip}, DIRECT~\cite{jones2021direct}, and
Whale~\cite{mirjalili2016whale} optimisation on five two-dimensional landscapes from the COCO BBOB~\cite{HansenEtAl2021COCO} suite, using 15 instances
and a budget of 8192 evaluations. Whale obtains the lowest mean final
regret on four of five functions and takes \(0.019\) seconds per run on
average, compared with \(1.430\) seconds for DIRECT, which is the second best.
We use Whale as the default
in the remaining experiments.

\paragraph{Warm starts and triangulations (RQ2).}
\Cref{fig:warm-and-lip} (left) shows that a moderate warm start
provides the best trade-off between verification speed and mesh size, although it is different for different problems.
Approximately $32$ points per axis substantially accelerate several
benchmarks while generally keeping the final simplex count near the
cold-start baseline. Finer initial meshes are less reliable and often produce many more simplices.
For the ablation study reported in \Cref{tab:rq5-ablation},
the CEGIS pipeline starts with a baseline cold-start of $2$ points per axis, and then each successive round estimates the previous number of points per axis in average, and uses that as its warm-start.

\paragraph{Distillation efficiency (RQ3).}
\Cref{tab:verification_summary} reports verification times and cell counts for 96 matched experiments. The median cell count was 101.8 million for the grid, 16,200 for Delaunay and 13,400 for Kuhn.
We also study the effect on the Lipshitz constant.  Given the two certificates types, \Cref{fig:warm-and-lip} (right) shows the reduction of the Lipschitz constant that the student is able to achieve with respect to the teacher, with three different methods to estimate the Lipschitz constant of the teacher: LipBaB~\cite{CDLipBaB2021}, weighted bound~\cite{CDBadings2025}, and the basic spectral bound~\cite{CDVirmaux2018}.

\paragraph{End-to-end certification (RQ4).}
Finally, we ablate the two axes of our augmented CEGIS pipeline: the
triangulation used for distillation, and whether a Whale-optimisation
refutation step runs after each teacher training round, before distillation.
\Cref{tab:verification_summary} shows that the refuter improves verification
success in some settings and substantially reduces verification time for
both mesh variants. Distillation has the strongest effect: mesh verification
is $95\%$--$97\%$ faster on jointly verified pairs, uses three orders of
magnitude fewer regions, and yields $35\times$--$38\times$ smaller
Lipschitz bounds.

\begin{table}[t]
\centering
\footnotesize
\setlength{\tabcolsep}{3pt}
\begin{tabular}{@{}lrcrrr@{}}
\toprule
 & & & \multicolumn{3}{c}{Median gain $A/B$}\\
\cmidrule(l){4-6}
Ablation $A\rightarrow B$ & Pairs & Verified & Time & Cells & Lip.\\
\midrule
\multicolumn{6}{@{}l}{\emph{Effect of refutation}}\\
$G\rightarrow G{+}R$ & 119 & $53\rightarrow59$ & $1.00\times$ & -- & --\\
$K\rightarrow K{+}R$ &  92 & $81\rightarrow81$ & $1.51\times$ & -- & --\\
$D\rightarrow D{+}R$ &  89 & $55\rightarrow69$ & $2.15\times$ & -- & --\\
\midrule
\multicolumn{6}{@{}l}{\emph{Effect of distillation}}\\
$G\rightarrow K$         &  70 & $52\rightarrow58$ & $26.3\times$ & $4{,}610\times$ & $37.9\times$\\
$G\rightarrow D$         & 101 & $45\rightarrow38$ & $37.0\times$ & $1{,}219\times$ & $34.8\times$\\
$G{+}R\rightarrow K{+}R$ &  79 & $59\rightarrow59$ & $23.3\times$ & $5{,}158\times$ & $36.3\times$\\
$G{+}R\rightarrow D{+}R$ & 108 & $56\rightarrow44$ & $38.5\times$ & $1{,}361\times$ & $34.1\times$\\
\bottomrule
\end{tabular}

\caption{
Paired ablations of the augmented CEGIS pipeline. $G$, $K$, and $D$
denote grid, Kuhn, and Delaunay verification; $+R$ adds the Whale refuter.
\emph{Pairs} counts jointly terminating experiments, and \emph{Verified} reports
successful verifications under $A$ and $B$. \emph{$B/A$} is the median cumulative
synthesis-time ratio, while \emph{$B$ wins} counts faster runs for $B$. \emph{Cells} and \emph{Lip.} are the median $A/B$ ratios of cell
counts and Lipschitz bounds, respectively.
}
\label{tab:rq5-ablation}
\end{table}

\section{Related Work}
\label{sec:related}

\paragraph{Classical certificate methods.}
Lyapunov, barrier, and ranking functions reduce trajectory properties to
one-step inequalities~\cite{CDPrajna2007,CDChakarov2013}. Constructing them by
hand is hard, so polynomial witnesses are usually synthesised through
sum-of-squares or semidefinite relaxations~\cite{CDPapachristodoulou2002}.
These methods produce the certificate directly. We produce it in two stages,
and verify only the second.

\paragraph{Neural certificate synthesis.}
Over continuous state spaces, candidates are increasingly learned instead:
neural networks have been used for Lyapunov functions, stabilising controllers,
and stochastic
certificates~\cite{CDRichards2018,CDChang2019,CDAbate2021,CDLechner2022,CDMathiesen2023},
in a learner--verifier loop that alternates training with counterexample
generation or formal verification~\cite{CDChatterjee2023,CDEdwards2024}. In all
of these the network is the object that must be verified and returned. Our verifier checks the mesh interpolant and returns it on success.

\paragraph{Verification of neural witnesses.}
Verifying a network is a well-studied problem in itself. Satisfiability and
mixed-integer encodings are exact but scale
poorly~\cite{CDKatz2017,CDTjeng2019}; abstract interpretation and linear
relaxations scale better and give up precision~\cite{CDGehr2018,CDZhang2018};
Lipschitz-based methods lift finitely many pointwise checks, at the cost of
conservative global constants~\cite{CDVirmaux2018,CDFazlyab2019}. Two recent
works attack that conservatism directly, through logarithmic certificates and
weighted norms~\cite{CDBadings2025}, and through certified local bounds from
branch and bound~\cite{CDLipBaB2021}. Distillation instead removes the network
from the verification problem, so its depth and width never enter the final
checks.

\paragraph{Piecewise-affine and witness-distillation methods.}
Piecewise-affine functions over simplicial complexes are classical proof
objects~\cite{CDGieslHafstein2012,CDHafsteinKellettLi2015}, and recent work
solves for their vertex values while adapting the mesh~\cite{CDStrong2025}. We
do not solve for vertex values; we read them off a trained teacher. Closer
still, CoNSAL extracts a symbolic candidate to guide counterexample search,
leaving formal validation separate~\cite{CDFeng2024}, and adaptive simplicial
verifiers refine a partition to tighten bounds on the network
itself~\cite{CDVertovec2025}. Finite refinement
under a positive margin is also new.

\paragraph{Abstraction and predictive distillation.}
Abstraction refinement and neural abstractions simplify the model while
preserving the behaviours that
matter~\cite{CDClarke2000,CDAbateNeuralAbstractions2022}; we leave the dynamics
untouched and simplify the witness. Predictive and policy distillation transfer
behaviour to a smaller student~\cite{CDHinton2015,CDRusu2016}, where low
prediction error is the goal. Here it is not enough: the student must satisfy
the certificate constraints everywhere, on its own. Simplicial interpolation
and adaptive refinement are standard
tools~\cite{CDCiarlet1978,CDVerfurth1996}; new is their use inside a
teacher--student architecture, with refinement driven by failed checks and a
termination guarantee.

\section{Conclusion}
\label{sec:conclusion}

We introduced certificate distillation for deterministic discrete-time dynamical systems. A neural teacher discovers a candidate shape, while a simpler student is verified and returned as the proof object. Simplicial mesh students expose exact local slopes and support local refinement without a Lipschitz bound for the teacher network. Soundness is independent of approximation quality. Finite termination follows from a positive teacher margin and regular refinement assumptions.
For stochastic dynamics, the verifier would need to bound the expected certificate value after one step. If it uses samples, it must also control the probability of false acceptance.

\section*{Acknowledgements}
This research was funded in whole or in part by
the European Research Council under Grant No.: ERC-2020-AdG 101020093 (VAMOS);
the ISTA Responsible AI Program, made possible through the support of Garrett Camp and the Camp Foundation;
by EPSRC grant EP/Y028872/1, Mathematical Foundations of Intelligence: An "Erlangen Programme" for AI.
The authors wish to acknowledge and thank the financial support of the UK Research and Innovation (UKRI) [Grant ref EP/Y030796/1] and the University of Bristol.

\bibliography{references}

\clearpage

\appendix

\section{Soundness of the Certificate Examples}
\label{app:certificate-soundness}

\begin{proposition}[Barrier soundness]
Let $\cert$ satisfy the barrier conditions of \Cref{ex:certs}. Then every trajectory starting in $\aX_0$ remains in $\aX_\safe$.
\end{proposition}
\begin{proof}
Assume a trajectory first enters $\aX_\unsafe$ at time $T$. Every state $x_t$ with $t<T$ is safe. The drift condition gives
$\cert(x_{t+1})\leq\cert(x_t)$ for $t<T$. Hence
$\cert(x_T)\leq\cert(x_0)\leq1-\delta$.
The unsafe condition gives $\cert(x_T)\geq1$, a contradiction.
\end{proof}

\begin{proposition}[Ranking soundness]
Let $\cert$ satisfy the ranking conditions of \Cref{ex:certs}. Then every trajectory starting in $\aX_0$ reaches $\aX_\reach$ in at most $\lfloor a/\epsilon\rfloor+1$ steps.
\end{proposition}
\begin{proof}
Suppose the trajectory does not reach $\aX_\reach$ during its first $T$ steps. Repeated application of the drift condition gives
$\cert(x_T)\leq\cert(x_0)-T\epsilon\leq a-T\epsilon$.
For $T=\lfloor a/\epsilon\rfloor+1$, the right-hand side is negative. This contradicts non-negativity of $\cert$.
\end{proof}

\section{Abstract Distillation Proofs}
\label{app:abstract-proofs}

\begin{proposition}[Teacher-independent soundness]
\label{prop:distillation-soundness}
Fix any teacher $\cert_\Theta$, any distillation structure $\Lambda$, and the
student $\cert_\Lambda=\Distill_\Lambda(\cert_\Theta)$. If a sound verifier
accepts $\cert_\Lambda$, then $\cert_\Lambda$ satisfies every constraint in
$\varphi$ and is therefore a valid certificate. This conclusion is independent
of the teacher, the distillation error, and the behaviour of the refuter.
\end{proposition}
\begin{proof}
For every constraint $i$, soundness of the verifier gives
$r_i(\cert_\Lambda)\leq\overline r_i$. Acceptance gives
$\overline r_i\leq0$ when $\lesssim_i$ is $\leq$, and
$\overline r_i<0$ when $\lesssim_i$ is $<$. Hence the drift is respectively
non-positive or strictly negative at every state in $\aR_i$. The verifier uses
no property of $\cert_\Theta$ in this implication.
\end{proof}

Empty target regions define vacuous constraints and are omitted below. For
every remaining constraint, the residual is finite because the functions are
continuous on the compact state space.
\begin{lemma}[Residual stability]
\label{lem:residual-stability}
For continuous functions $\cert$ and $\widetilde\cert$, let
$e=|\widetilde\cert-\cert|$. Pointwise, for every $\cX\in\aR_i$,
\begin{align}
\label{eq:pointwise-residual-stability}
\left|
\drift_{\mc,\widetilde\cert}^{\psi_i}(\cX)
-\drift_{\mc,\cert}^{\psi_i}(\cX)
\right|
\leq |\alpha_i|e(\cX)+|\beta_i|e(\dP(\cX)).
\end{align}
Consequently,
\begin{align*}
 \left|r_i(\widetilde\cert)-r_i(\cert)\right|
 \leq (|\alpha_i|+|\beta_i|)
 \norm{\widetilde\cert-\cert}_\infty.
\end{align*}
More locally,
\begin{align*}
 r_i(\widetilde\cert)
 \leq r_i(\cert)
 +|\alpha_i|\sup_{x\in\aR_i}e(x)
 +|\beta_i|\sup_{x\in\aR_i}e(\dP(x)).
\end{align*}
\end{lemma}
\begin{proof}
Subtracting the two drift expressions cancels $\gamma_i$; the triangle
inequality gives \Cref{eq:pointwise-residual-stability}. Taking the supremum
over $\cX\in\aR_i$ gives the local bound. Since $\dP(\cX)\in\aX$, both local
errors are at most the uniform error. Applying the same argument after
exchanging $\cert$ and $\widetilde\cert$ gives the absolute residual bound.
\end{proof}

\begin{proof}[Derivation of \Cref{eq:termination-spine}]
Apply \Cref{lem:residual-stability} with $\cert=\cert_\Theta$ and
$\widetilde\cert=\cert_n$, and use $r_i(\cert_\Theta)=-m_i$:
\begin{align*}
r_i(\cert_n)
&\leq r_i(\cert_\Theta)
      +(|\alpha_i|+|\beta_i|)\norm{\cert_n-\cert_\Theta}_\infty\\
&=-m_i+(|\alpha_i|+|\beta_i|)\norm{\cert_n-\cert_\Theta}_\infty.
\end{align*}
\end{proof}
\begin{proof}[Proof of \Cref{thm:abstract-termination}]
For the first claim, fix a constraint $i$. Convergence of the student gives an
index $N_i$ such that
$(|\alpha_i|+|\beta_i|)\norm{\cert_n-\cert_\Theta}_\infty<m_i$
for all $n\geq N_i$. By \Cref{eq:termination-spine}, $r_i(\cert_n)<0$ for such
$n$. The residual is strictly negative, so both strict and non-strict relations
are satisfied. Taking $N=\max_iN_i$ shows that $\cert_n$ satisfies every
constraint for $n\geq N$.

For the second claim, let $m_j<0$, so $r_j(\cert_\Theta)>0$. By
\Cref{lem:residual-stability}, $r_j(\cert_n)\to r_j(\cert_\Theta)$, and hence
$r_j(\cert_n)>0$ for all sufficiently large $n$. These students violate
constraint $j$. Any sound verifier reports an upper bound
$\overline r_j\geq r_j(\cert_n)>0$ and therefore cannot accept them.
\end{proof}

When $m_i=0$, the theorem deliberately makes no claim. In
particular, for a strict constraint, $r_i(\cert_\Theta)=0$ may arise either
because equality is attained (so the teacher is invalid) or because all
pointwise inequalities are strict but there is no uniform margin. Uniform
approximation alone does not distinguish these cases.

\section{Affine Form and Approximation Proofs}
\label{app:mesh-proofs}

\begin{lemma}[Piecewise-affine form]
\label{lem:piecewise-affine}
The function in \Cref{eq:mesh-interpolation} is continuous and affine on every simplex, with gradient given by \Cref{eq:mesh-gradient}.
\end{lemma}
\begin{proof}
Write $x=v_0+M_\aC\mu$, where
$\mu=(\lambda_1,\ldots,\lambda_d)^\top$ and
$\lambda_0=1-\mathbf{1}^\top\mu$.
Substitution in \Cref{eq:mesh-interpolation} gives
\begin{align*}
\cert_\aT(x)
=\cert_\Theta(v_0)+\vB_\aC^\top M_\aC^{-1}(x-v_0).
\end{align*}
This is affine and has gradient $M_\aC^{-\top}\vB_\aC$. On a shared face, both incident affine functions interpolate the same vertex values. Uniqueness of affine interpolation on that face makes their restrictions equal. Hence the global function is continuous.
\end{proof}

\begin{lemma}[Interpolation and slope bounds]
\label{lem:mesh-bounds}
If $\cert_\Theta$ is $\gamma_\Theta$-Lipschitz, then, for every
$\aC\in\aT$,
\begin{align*}
\sup_{\cX\in\aC}
|\cert_\aT(\cX)-\cert_\Theta(\cX)|
&\leq\gamma_\Theta\diam(\aC),\\
\gamma_\aC^{\cert}
&\leq c_{\rm sh}(\aC)\gamma_\Theta.
\end{align*}
In particular, the first inequality is \Cref{eq:mesh-error}.
\end{lemma}
\begin{proof}
For $\cX=\sum_j\lambda_j\cV_j$ in a simplex $\aC$,
\begin{align*}
|\cert_\aT(\cX)-\cert_\Theta(\cX)|
&\leq\sum_j\lambda_j
 |\cert_\Theta(\cV_j)-\cert_\Theta(\cX)|\\
&\leq \gamma_\Theta\sum_j\lambda_j\norm{\cV_j-\cX}
\leq \gamma_\Theta\diam(\aC).
\end{align*}
For the slope, every entry of $\vB_\aC$ has absolute value at most
$\gamma_\Theta\diam(\aC)$. Thus
$\norm{\vB_\aC}_2\leq\sqrt d\gamma_\Theta\diam(\aC)$ and
\begin{align*}
\gamma_\aC^{\cert}
=\norm{\mM_\aC^{-\top}\vB_\aC}_2
\leq\sqrt d\,\diam(\aC)
\norm{\mM_\aC^{-1}}_2\gamma_\Theta
=c_{\rm sh}(\aC)\gamma_\Theta.
\end{align*}
\end{proof}

\begin{lemma}[Lipschitz constant on a convex mesh region]
\label{lem:pwa-lipschitz}
Let $\aB\subseteq\aX$ be nonempty and convex. A continuous piecewise-affine
mesh function is Lipschitz on $\aB$ with constant
$\max\{\gamma_\aC^{\cert}:\aC\cap\aB\neq\emptyset\}$.
\end{lemma}
\begin{proof}
For $\cX,\cY\in\aB$, the line segment from $\cX$ to $\cY$ lies in
$\aB$ and crosses finitely many simplices. Split the segment at all crossings.
On each subsegment, the function is affine with gradient norm at most the
stated maximum. Summing the changes over the collinear subsegments yields the
bound.

\end{proof}

\section{Sound Local Verification Proofs}

\begin{lemma}[Global neural-drift regularity]
\label{lem:global-drift-regularity}
If $\cert_\Theta$ is $\gamma_\Theta$-Lipschitz and $\dP$ is
$\gamma_\aX$-Lipschitz, then the drift of constraint $\psi_i$ is Lipschitz
with constant
$(|\alpha_i|+|\beta_i|\gamma_\aX)\gamma_\Theta$.
\end{lemma}
\begin{proof}
For $\cX,\cY\in\aR_i$, the triangle inequality gives
\begin{align*}
&|\drift_{\mc,\cert_\Theta}^{\psi_i}(\cX)
  -\drift_{\mc,\cert_\Theta}^{\psi_i}(\cY)|\\
&\quad\leq
|\alpha_i|\gamma_\Theta\norm{\cX-\cY}
+|\beta_i|\gamma_\Theta
  \norm{\dP(\cX)-\dP(\cY)}\\
&\quad\leq
(|\alpha_i|+|\beta_i|\gamma_\aX)\gamma_\Theta
\norm{\cX-\cY}.
\end{align*}
The temporal displacement bound $\gamma_T$ is not used in this argument or in
the mesh-verification and refinement proofs; those proofs use only spatial or
local Lipschitz bounds on $\dP$.
\end{proof}

\begin{lemma}[Local drift regularity]
\label{lem:local-drift-regularity}
Let $\aU_{i,\aC}$ be nonempty, let
$\dP(\aU_{i,\aC})\subseteq\aB_{i,\aC}$ for a convex
$\aB_{i,\aC}\subseteq\aX$, and let $\gamma_{i,\aC}$ be a certified
Lipschitz constant of $\dP$ on $\aU_{i,\aC}$. Then the drift of
$\cert_\aT$ is Lipschitz on $\aU_{i,\aC}$ with constant
$\gamma_{i,\aC}^{\drift}$ from \Cref{eq:drift-lipschitz}.
\end{lemma}
\begin{proof}
For $\cX,\cX'\in\aU_{i,\aC}$, the current-state term changes by at most
$|\alpha_i|\gamma_\aC^{\cert}\norm{\cX-\cX'}$.
The points $\dP(\cX)$ and $\dP(\cX')$ lie in the convex enclosure
$\aB_{i,\aC}$.
By \Cref{lem:pwa-lipschitz}, the mesh certificate changes there by at most
$\gamma_{i,\aC}^{\rm succ}
\norm{\dP(\cX)-\dP(\cX')}$. The dynamics bound makes this at most
$\gamma_{i,\aC}\gamma_{i,\aC}^{\rm succ}
\norm{\cX-\cX'}$. Multiplying by $|\beta_i|$ and adding the two terms gives
\Cref{eq:drift-lipschitz}.
\end{proof}

\begin{proof}[Proof of \Cref{thm:mesh-verification}]
Fix an active pair $(i,\aC)$ and a state
$\cX\in\aU_{i,\aC}$. By \Cref{lem:local-drift-regularity},
\begin{align*}
\drift_{\mc,\cert_\aT}^{\psi_i}(\cX)
&\leq
\drift_{\mc,\cert_\aT}^{\psi_i}(\bar\cX_{i,\aC})
+\gamma_{i,\aC}^{\drift}
  \norm{\cX-\bar\cX_{i,\aC}}\\
&\leq
\drift_{\mc,\cert_\aT}^{\psi_i}(\bar\cX_{i,\aC})
+\gamma_{i,\aC}^{\drift}\rho_{i,\aC}
\mathrel{\lesssim_i}0.
\end{align*}
For non-strict constraints the displayed bound is non-positive. For strict constraints it is strictly negative. The active regions cover every target region, so all constraints hold.
\end{proof}

For completeness, the following special case replaces the Lipschitz
relaxation by finitely many exact vertex checks and can be used as an optional
verifier optimisation.

\begin{proposition}[Exact affine check]
\label{prop:exact-affine-check}
Suppose $\aU_{i,\aC}$ is a nonempty polytope,
$\dP(\cX)=\mA\cX+\vB$ on $\aU_{i,\aC}$, and
$\dP(\aU_{i,\aC})$ lies in one successor simplex $\aC'$. Then the drift is
affine on $\aU_{i,\aC}$, and the constraint holds there exactly when it holds
at every vertex of $\aU_{i,\aC}$.
\end{proposition}
\begin{proof}
The mesh certificate is affine on $\aC$ and on $\aC'$. Composing the affine
piece on $\aC'$ with $\mA\cX+\vB$ is affine, so the full drift is affine.
An affine function reaches its maximum over a nonempty compact polytope at a
vertex. This proves the equivalence for both relations $\leq$ and $<$.
\end{proof}

\section{Refinement and Termination}
\label{app:refinement-proof}

\begin{proof}[Proof of \Cref{thm:mesh-termination}]
Fix an active pair $(i,C)$ and abbreviate $h=h_{i,C}$. At the representative point, \Cref{lem:mesh-bounds} and residual stability give
\begin{align*}
\drift_{\mc,\cert_\aT}^{\psi_i}(\bar x)
\leq -\varepsilon+(|\alpha_i|+|\beta_i|)\gamma_\Theta h.
\end{align*}
Shape regularity and \Cref{lem:mesh-bounds} give
$\gamma_C^{\cert}\leq c_{\rm sh}\gamma_\Theta$ and
$\gamma_{i,C}^{\rm succ}\leq c_{\rm sh}\gamma_\Theta$.
Since $\rho_{i,C}\leq\diam(C)\leq h$,
\begin{align*}
\gamma_{i,C}^{\drift}\rho_{i,C}
\leq c_{\rm sh}\gamma_\Theta(|\alpha_i|+|\beta_i|K)h.
\end{align*}
The left-hand side of \Cref{eq:local-mesh-check} is therefore at most
\begin{align*}
-\varepsilon+\gamma_\Theta h\left[(|\alpha_i|+|\beta_i|)
+c_{\rm sh}(|\alpha_i|+|\beta_i|K)\right].
\end{align*}
It is at most $-\varepsilon/2$ under \Cref{eq:mesh-threshold}, so both strict and non-strict checks pass. Let $h^\star$ denote the positive threshold in \Cref{eq:mesh-threshold}. Any failed obligation has a current or successor cell with diameter larger than $h^\star$. Starting from a finite mesh, finite branching and uniform contraction imply that the refinement forest contains only finitely many cells with diameter larger than $h^\star$. The fair largest-cell policy cannot ignore any such cell that sustains a failed obligation. It therefore removes all failed obligations after finitely many refinements.
\end{proof}

\paragraph{Role of shape regularity and contraction.}
The value approximation bound needs only small diameters. The slope bound also
needs a uniform bound on $c_{\rm sh}(\aC)$; a thin simplex may have small
diameter and a large interpolant gradient. Compatible simplicial bisection
schemes generate finitely many similarity classes and supply the required
shape control~\cite{CDMaubach1995,CDTraxler1997}. For common schemes,
diameter contraction may be guaranteed only after a uniformly bounded number
of bisection generations, rather than for every immediate child. Grouping such
a bounded block into one abstract refinement step gives the uniformly
contracting tree used in the proof.

Ordinary Delaunay point insertion and retriangulation is not necessarily
nested, so the termination theorem applies to it only if the implementation
separately establishes nesting, block contraction, and a uniform shape bound.
In dimensions above two, monitoring face angles alone does not exclude slivers;
a direct bound on $c_{\rm sh}$, or an equivalent radius-ratio condition, is
needed. Sound local verification itself requires only a conforming current
mesh and remains valid without these termination assumptions.

\begin{figure*}
\centering
\includegraphics[width=0.84\linewidth]{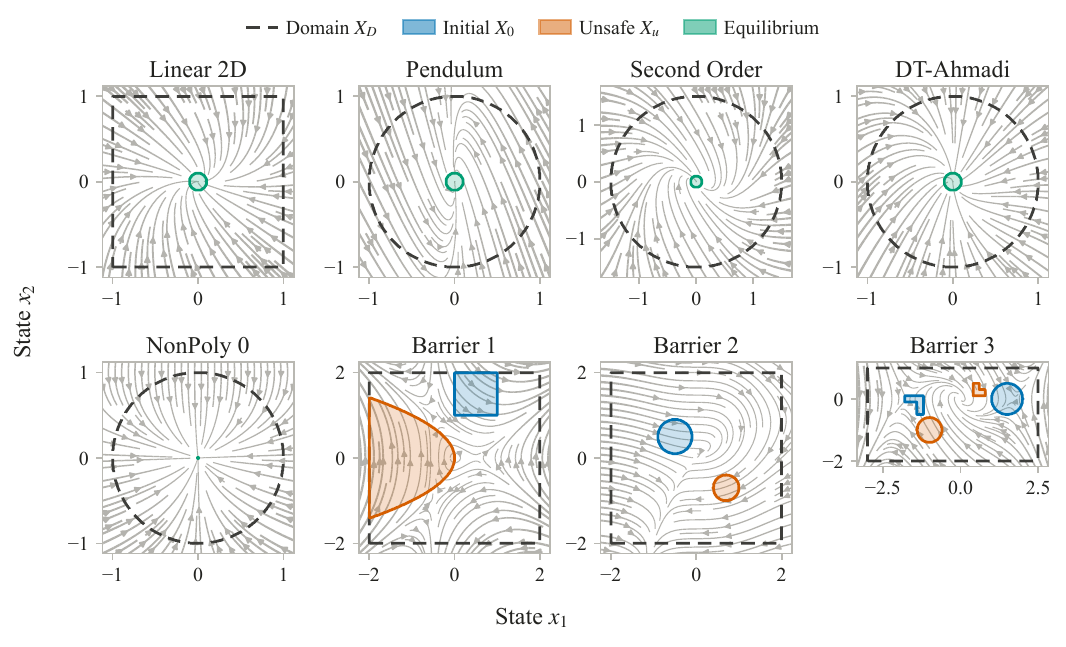}
\caption{Phase plots for all 2D problems. Contour lines indicate the flow of the system. Problem specific sets are shaded in different colours. If the initial set is not marked, it is by default the whole domain.}
\label{fig:phase_plots}
\end{figure*}

\section{Synthesis Algorithm and Complexity}
\label{app:algorithm}

\paragraph{End-to-end CEGIS procedure.}
The synthesis procedure takes an initial data set $\aD$, an initial conforming
mesh $\aT_0$, training margins $\xi_i>0$, certified dynamics bounds and
geometric query routines, and a per-teacher refinement budget
$B\in\NN\cup\{\infty\}$. It repeats the following steps.
\begin{enumerate}
    \item Train a teacher $\cert_\Theta$ on $\aD$ and set
    $\aT\gets\aT_0$.
    \item Distil $\cert_\Theta$ on $\aT$. Teacher values are evaluated and
    cached at the mesh vertices; after refinement, only newly inserted vertices
    require new teacher evaluations.
    \item Run the sound verifier on every active constraint--simplex pair. If
    all checks pass, return the mesh student. Otherwise, let $F$ contain the
    failed pairs together with their current and successor cells.
    \item Search the active regions in $F$ for a teacher defect. For
    $d_i(\cX)=\drift_{\mc,\cert_\Theta}^{\psi_i}(\cX)$, a genuine violation
    is
    \begin{align*}
    d_i(\cX)>0&\quad\text{when }\lesssim_i\text{ is }\leq,\\
    d_i(\cX)\geq0&\quad\text{when }\lesssim_i\text{ is }<.
    \end{align*}
    If the original constraint is satisfied at $\cX$, i.e.,
    $d_i(\cX)\mathrel{\lesssim_i}0$, but $d_i(\cX)>-\xi_i$, the point is
    low-margin feedback rather than a validity counterexample. Thus equality is
    low-margin feedback for a non-strict constraint, but a genuine violation
    for a strict constraint. Add either kind of returned point to $\aD$ and
    restart at Step~1.
    \item If the refuter returns no point and budget remains, select a
    maximum-diameter cell among those implicated by $F$, refine it with the
    conformity closure, and return to Step~2 with the same teacher. If the
    budget is exhausted, augment $\aD$ with evaluated states from the failed
    regions and restart at Step~1.
\end{enumerate}
An incomplete refuter may miss a violation or a low-margin point. This can
cause unnecessary refinement, budget exhaustion, or nontermination of the
outer loop, but it cannot cause false acceptance because the only return path
is Step~3 and \Cref{prop:distillation-soundness} applies there.

\paragraph{Complexity.}
Let $N=|\aT|$, $V=|\aV(\aT)|$, and let $A\leq kN$ be the number of active
constraint--simplex pairs. Distillation requires $V$ teacher evaluations on a
fresh mesh and only one evaluation per new vertex under incremental refinement.
Naively forming and inverting all simplex matrices costs $O(Nd^3)$, after which
each gradient costs $O(d^2)$; cached matrices and slopes use $O(Nd^2)$ space.
For an active pair $(i,\aC)$, verification makes one dynamics query and one
point-location query for $\dP(\bar\cX_{i,\aC})$. It must additionally perform
a range/intersection query that enumerates every simplex meeting
$\aB_{i,\aC}$. If $s_{i,\aC}$ simplices are returned, successor-slope
processing costs $O(s_{i,\aC})$ plus the spatial-index query cost. Without a
spatial index this search can cost $O(N)$ per pair, and
$\sum_{(i,\aC)}s_{i,\aC}$ can be $O(kN^2)$ in the worst case. The cost of
forming $\aR_i\cap\aC$ is representation-dependent and is additional.

For a fixed bounded box, a uniform Kuhn mesh with grid spacing $\eta$ contains
$O(\eta^{-d})$ grid cells and $O(d!\eta^{-d})$ simplices. The method is
therefore aimed at low- and moderate-dimensional systems. Adaptivity can
substantially reduce the realised number of cells when difficult regions are
localised, but it does not remove the worst-case dependence on dimension.

\begin{figure*}[t]
\centering
\includegraphics[width=0.94\linewidth]{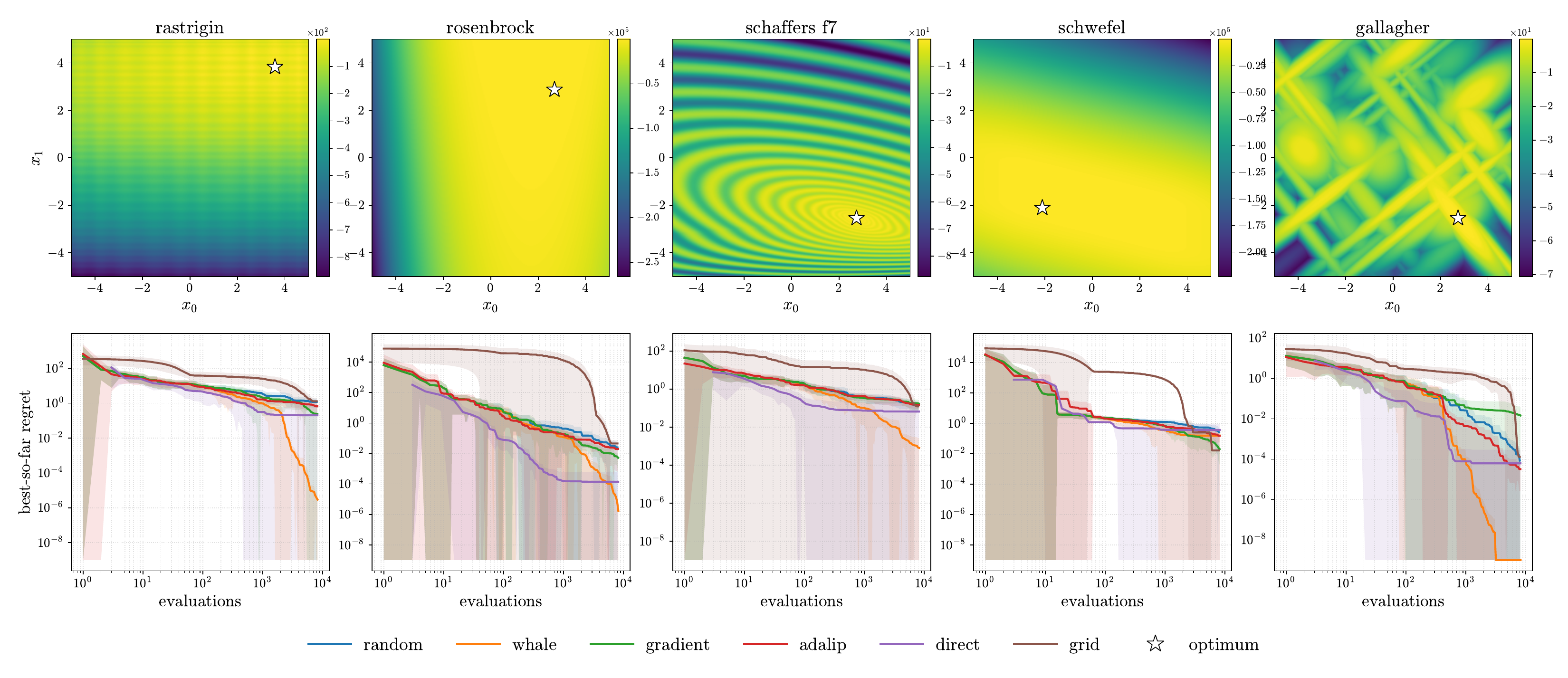}
\caption{The five two-dimensional optimisation landscapes used to stress-test
the refuter. The objectives are negated so that brighter values are closer to
the maximiser, marked by a star. Beneath each benchmark shows the best-so-far regret against objective evaluations (RQ1). Lines are means and shaded regions show one population standard deviation. The log-scale bands are clipped where mean minus standard deviation is non-positive.}
\label{fig:benchmarks_refuters}
\end{figure*}

\begin{figure}[t]
\centering
\includegraphics[width=0.90\linewidth]{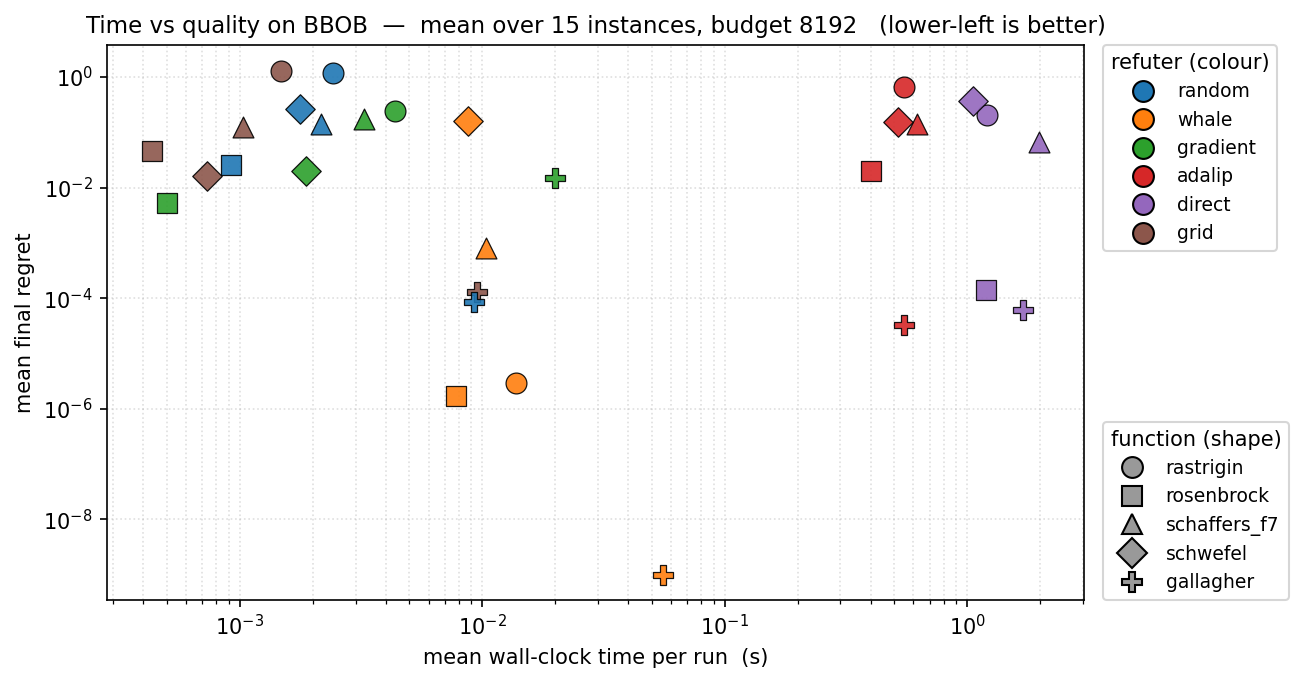}
\caption{RQ1 final quality against wall-clock time, averaged over 15
instances. Lower and further left is better. Whale gives the most consistent
final quality--time trade-off.}
\label{fig:refuter-time-quality}
\end{figure}

\section{Experimental Setup and Additional Results}
\label{app:experiments}

\subsection{Benchmarks and Measurement Protocol}
\label{app:exp-setup}

FOSSIL~2.0 uses neural templates inside a CEGIS loop and discharges the final
obligations with an SMT solver over an explicit model of the
dynamics~\cite{CDEdwards2024}. We reuse its safety and stability portfolio as
benchmark provenance. Our implementation instead evaluates the transition map
through an oracle, while taking the certified local dynamics bounds
\(\gamma_{i,\aC}\) as part of the verification input. This separates the information
needed to evaluate a transition from the symbolic representation used by the
verifier.

Apart from the Fossil problems, we also consider a linear system that we can define in two and three dimensions. It is defined as $\dP(\cX)=\mA\cX$ on the box $\aX=[-1,1]^d$, where $\mA\in\RN^{d\times d}$ is randomly generated and then scaled so that $\max\{\norm{\mA}_2,\norm{\mA}_\infty\}=0.8$. The scaling makes the map a strict contraction, $\norm{\mA}_2\le 0.8<1$, so the origin is globally exponentially stable and $\cert(\cX)=\norm{\cX}_2^2$ is an analytic
certificate.
In \Cref{fig:phase_plots}, we illustrate each of the 2D problems with its corresponding phase plot, including their relevant sets -- initial and target (aka equilibrium) for reachability, initial and unsafe for safety.

\subsection{Training procedure and hyperparameters}

Every neural network consists of 3 hidden layers, each with 128 neurons and ReLU activations between them. The single output neuron is given a sigmoid activation in the case of Lyapunov certificates to ensure $V > 0$.

Training minimises a differentiable surrogate of the point-wise conditions. Each obligation becomes a hinge (ReLU) penalty on its constraint residual, and the loss is zero once a point satisfies the condition. For a Lyapunov certificate the single term is the decrease residual $\max\bigl(0,\; V(f(x)) - V(x) + \varepsilon\bigr)$ over the domain minus the equilibrium. For a barrier the loss sums three hinges: $B \le -\text{margin}$ on the initial set, $B \ge +\text{margin}$ on the unsafe set, and the $\gamma$-exponential step condition $\max\bigl(0,\; B(f(x)) - (1-\gamma)\,B(x)\bigr)$ on the safe side $\{B \le 0\}$. At train time $\gamma$ is set to $0.1$ to help with gradient flow. Optimisation is minibatch Adam with a learning-rate schedule beginning at $0.001$.

\subsection{Computational Resources}
All experiments were conducted on nodes equipped with AMD EPYC 9654 CPUs. Each experimental task was allocated 4 CPU cores, 200GB of RAM, and a maximum wall time of 24 hours.

\begin{figure*}[t]
    \centering
    \includegraphics[width=0.94\linewidth]{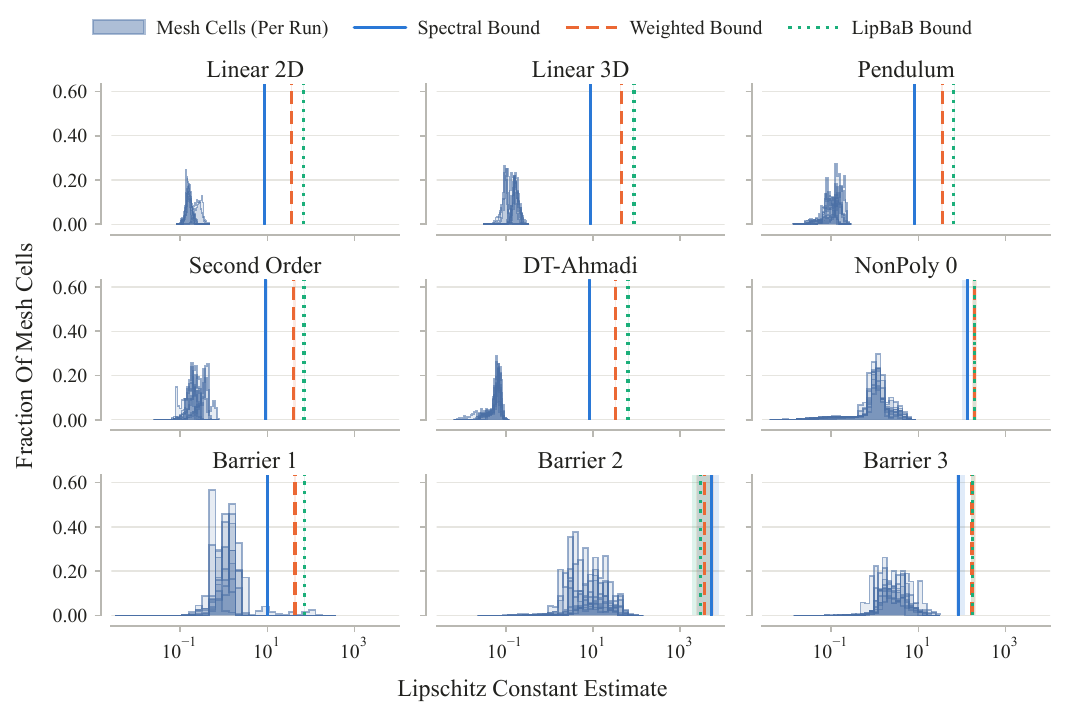}
    \caption{Distributions of the exact local Lipschitz constants of the final mesh certificate for each benchmark. Each overlaid histogram corresponds to one of 10 distillation runs, while the vertical lines show the spectral, weighted, and LipBaB bounds for the neural teacher.}
    \label{fig:lip-hist}
\end{figure*}

\subsection{RQ1: Refuter Optimisation}
\label{app:rq1}

The refuter solves a bounded black-box maximisation problem over a failed mesh
region. To choose its optimiser independently of a particular certificate, we
use five two-dimensional BBOB landscapes: Rastrigin, Rosenbrock, Schaffers F7,
Schwefel, and Gallagher. \Cref{fig:benchmarks_refuters} illustrates one instance
of each. These are stress tests for the refuter, not dynamical-system
benchmarks.

Each method is run on 15 instances with a budget of 8192 evaluations.
Regret is the difference between the known
optimum and the best value found. Small negative regrets at numerical precision
are treated as zero in log-scale plots.

Whale has the best average rank by mean final regret, \(1.6\), and wins
Rastrigin, Rosenbrock, Schaffers F7, and Gallagher. Grid search wins Schwefel.
DIRECT has strong median performance and leads early in the evaluation budget,
but takes \(1.430\) seconds per run on average, versus \(0.019\) seconds for
Whale. \Cref{fig:refuter-time-quality,fig:benchmarks_refuters} show the final
trade-off and the budget-dependent behaviour.

This proxy isolates black-box optimisation behaviour, and supports the choice of Whale as the default for the remainder of the study.

\begin{figure}[t]
    \centering
    \begin{subfigure}{0.49\linewidth}
        \centering
        \includegraphics[width=\textwidth]{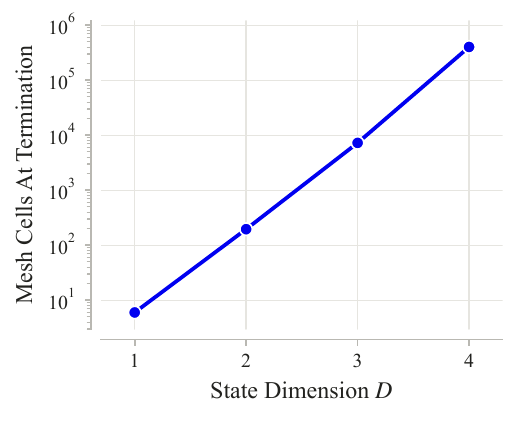}
    \end{subfigure}
    \hfill
    \begin{subfigure}{0.49\linewidth}
        \centering
        \includegraphics[width=\textwidth]{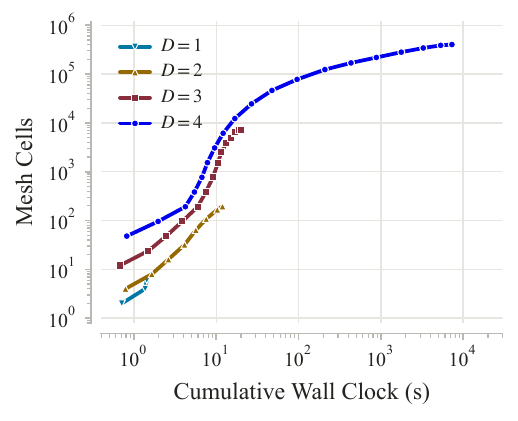}
    \end{subfigure}
    \caption{\textbf{Left:} Scaling of certificate mesh size.
    \textbf{Right:} Evolution of mesh size over time in the distillation process.}
        \label{fig:scaling}
\end{figure}

\subsection{RQ3: Distillation Efficiency}
\label{app:rq3}
\Cref{fig:lip-hist} shows, for each benchmark, the overlaid distributions of the exact local slopes of the final mesh certificate across ten distillation runs; the vertical lines indicate three global Lipschitz bounds for the neural teacher. The mesh slopes are consistently concentrated well below these bounds, often by several orders of magnitude, with similar distributions across runs. The verifier uses the exact local slopes of the mesh. Since the teacher's plotted values are upper bounds, the comparison alone cannot establish that the mesh function is smoother.

\subsection{RQ5: Dimensional Scaling}
\label{app:rq4}

The dimensional study uses the linear problem family in dimensions
\(d\in\{1,2,3,4\}\) with an enlarged equilibrium set. For each dimension, we fix the teacher to the known analytic certificate $\cert = \lVert x \rVert^{2}$. Using the Kuhn triangulation, we record wall-clock time and mesh size.
The results are reported in \Cref{fig:scaling}.

\Cref{fig:scaling} (left) shows how the final mesh size grows exponentially with the dimension of the problem, as expected.
\Cref{fig:scaling} (right) shows the mesh size at each intermediate stage, plotted against the accumulated computation time. The mesh grows rapidly in the early iterations. As the verifier resolves more cells, fewer require further refinement.

\setlength{\leftmargini}{20pt}
\makeatletter\def\@listi{\leftmargin\leftmargini \topsep .5em \parsep .5em \itemsep .5em}
\def\@listii{\leftmargin\leftmarginii \labelwidth\leftmarginii \advance\labelwidth-\labelsep \topsep .4em \parsep .4em \itemsep .4em}
\def\@listiii{\leftmargin\leftmarginiii \labelwidth\leftmarginiii \advance\labelwidth-\labelsep \topsep .4em \parsep .4em \itemsep .4em}\makeatother

\setcounter{secnumdepth}{0}
\renewcommand\thesubsection{\arabic{subsection}}
\renewcommand\labelenumi{\thesubsection.\arabic{enumi}}

\newcounter{checksubsection}
\newcounter{checkitem}[checksubsection]

\newcommand{\checksubsection}[1]{\refstepcounter{checksubsection}\paragraph{\arabic{checksubsection}. #1}\setcounter{checkitem}{0}}

\newcommand{\checkitem}{\refstepcounter{checkitem}\item[\arabic{checksubsection}.\arabic{checkitem}.]}
\newcommand{\question}[2]{\normalcolor\checkitem #1 #2 \color{blue}}
\newcommand{\ifyespoints}[1]{\makebox[0pt][l]{\hspace{-15pt}\normalcolor #1}}

\section*{Reproducibility Checklist}

\vspace{1em}
\hrule
\vspace{1em}

\checksubsection{General Paper Structure}
\begin{itemize}

\question{Includes a conceptual outline and/or pseudocode description of AI methods introduced}{(yes/partial/no/NA)}
yes

\question{Clearly delineates statements that are opinions, hypothesis, and speculation from objective facts and results}{(yes/no)}
yes

\question{Provides well-marked pedagogical references for less-familiar readers to gain background necessary to replicate the paper}{(yes/no)}
No

\end{itemize}
\checksubsection{Theoretical Contributions}
\begin{itemize}

\question{Does this paper make theoretical contributions?}{(yes/no)}
yes

	\ifyespoints{\vspace{1.2em}If yes, please address the following points:}
        \begin{itemize}

	\question{All assumptions and restrictions are stated clearly and formally}{(yes/partial/no)}
	yes

	\question{All novel claims are stated formally (e.g., in theorem statements)}{(yes/partial/no)}
	yes

	\question{Proofs of all novel claims are included}{(yes/partial/no)}
	yes

	\question{Proof sketches or intuitions are given for complex and/or novel results}{(yes/partial/no)}
	partial

	\question{Appropriate citations to theoretical tools used are given}{(yes/partial/no)}
	partial

	\question{All theoretical claims are demonstrated empirically to hold}{(yes/partial/no/NA)}
	partial

	\question{All experimental code used to eliminate or disprove claims is included}{(yes/no/NA)}
	NA

	\end{itemize}
\end{itemize}

\checksubsection{Dataset Usage}
\begin{itemize}

\question{Does this paper rely on one or more datasets?}{(yes/no)}
yes

\ifyespoints{If yes, please address the following points:}
\begin{itemize}

	\question{A motivation is given for why the experiments are conducted on the selected datasets}{(yes/partial/no/NA)}
	yes

	\question{All novel datasets introduced in this paper are included in a data appendix}{(yes/partial/no/NA)}
	yes

	\question{All novel datasets introduced in this paper will be made publicly available upon publication of the paper with a license that allows free usage for research purposes}{(yes/partial/no/NA)}
	yes

	\question{All datasets drawn from the existing literature (potentially including authors' own previously published work) are accompanied by appropriate citations}{(yes/no/NA)}
	yes

	\question{All datasets drawn from the existing literature (potentially including authors' own previously published work) are publicly available}{(yes/partial/no/NA)}
	yes

	\question{All datasets that are not publicly available are described in detail, with explanation why publicly available alternatives are not scientifically satisficing}{(yes/partial/no/NA)}
	NA

\end{itemize}
\end{itemize}

\checksubsection{Computational Experiments}
\begin{itemize}

\question{Does this paper include computational experiments?}{(yes/no)}
yes

\ifyespoints{If yes, please address the following points:}
\begin{itemize}

	\question{This paper states the number and range of values tried per (hyper-) parameter during development of the paper, along with the criterion used for selecting the final parameter setting}{(yes/partial/no/NA)}
	parital

	\question{Any code required for pre-processing data is included in the appendix}{(yes/partial/no)}
	yes

	\question{All source code required for conducting and analyzing the experiments is included in a code appendix}{(yes/partial/no)}
	yes

	\question{All source code required for conducting and analyzing the experiments will be made publicly available upon publication of the paper with a license that allows free usage for research purposes}{(yes/partial/no)}
	yes

	\question{All source code implementing new methods have comments detailing the implementation, with references to the paper where each step comes from}{(yes/partial/no)}
	yes

	\question{If an algorithm depends on randomness, then the method used for setting seeds is described in a way sufficient to allow replication of results}{(yes/partial/no/NA)}
	partial

	\question{This paper specifies the computing infrastructure used for running experiments (hardware and software), including GPU/CPU models; amount of memory; operating system; names and versions of relevant software libraries and frameworks}{(yes/partial/no)}
	yes

	\question{This paper formally describes evaluation metrics used and explains the motivation for choosing these metrics}{(yes/partial/no)}
	partial

	\question{This paper states the number of algorithm runs used to compute each reported result}{(yes/no)}
	yes

	\question{Analysis of experiments goes beyond single-dimensional summaries of performance (e.g., average; median) to include measures of variation, confidence, or other distributional information}{(yes/no)}
	yes

	\question{The significance of any improvement or decrease in performance is judged using appropriate statistical tests (e.g., Wilcoxon signed-rank)}{(yes/partial/no)}
	no

	\question{This paper lists all final (hyper-)parameters used for each model/algorithm in the paper’s experiments}{(yes/partial/no/NA)}
	parital

\end{itemize}
\end{itemize}

\end{document}